\documentclass[dvipsnames]{mochi2report}

\title{Mochi 2: Scaling Next-Frame Prediction\texorpdfstring{\\}{ }for Generalist Robot Intelligence}
\author{Genmo team}
\metadata[Project and videos]{\href{https://www.genmo.ai/blog/mochi2}{genmo.ai/blog/mochi2}}
\newcommand{\molmospacesScore}{59.59}
\titlefigure{\begin{minipage}{\linewidth}
\centering
\includegraphics[width=\linewidth]{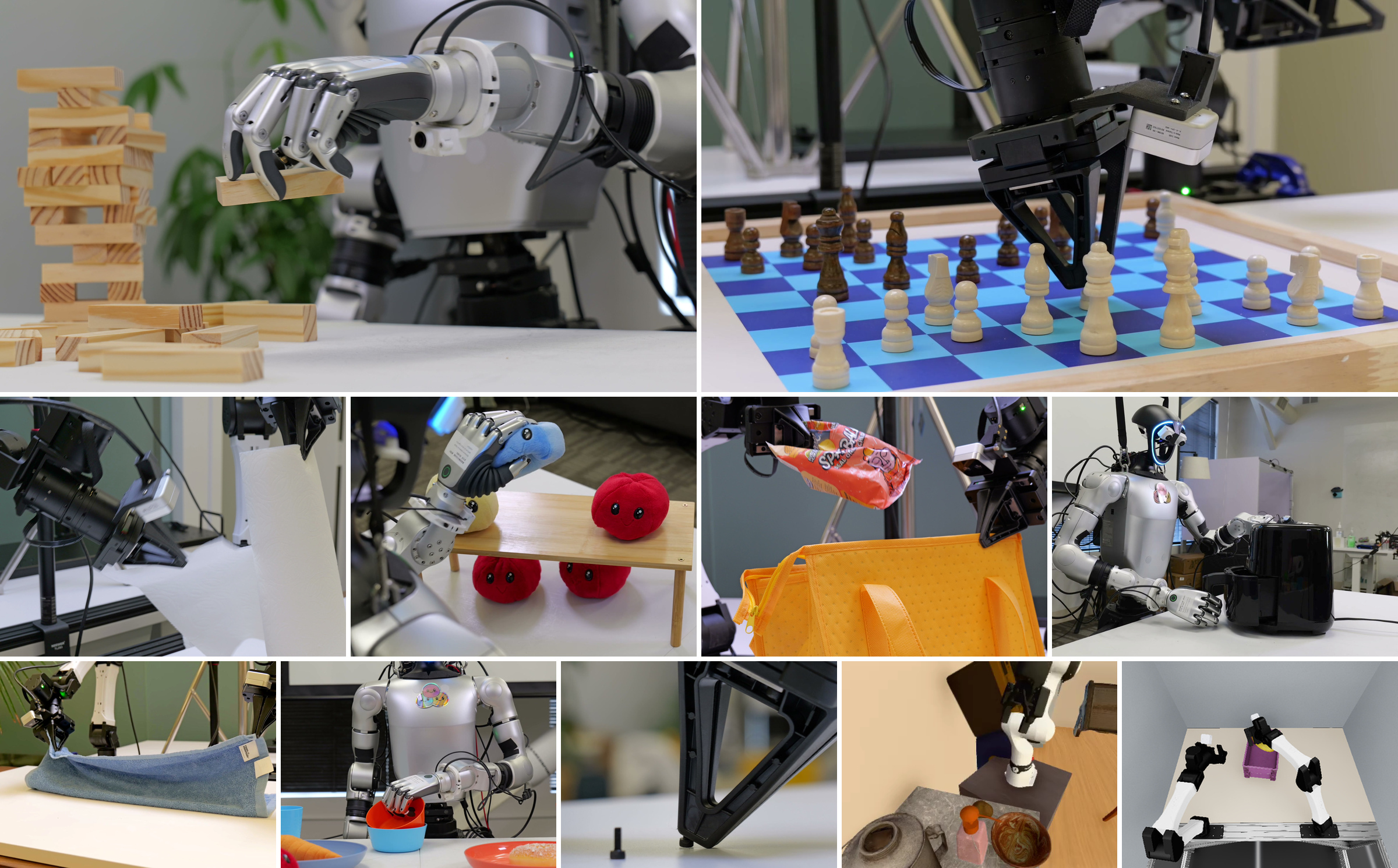}
\captionsetup{skip=5pt}
\captionof{figure}{\captionlead{Mochi 2 unifies zero-shot robot control and action-conditioned simulation with a single 45B-parameter generalist world model.}
Images show physical bimanual YAM and
Unitree G1 humanoid control, plus control of simulated robots in MolmoSpaces and
SoftMimicGen, with no task- or robot-specific fine-tuning.}
\label{fig:front-page-demonstrations}
\end{minipage}
}
\renewcommand{\placeholder}[1]{}
\renewcommand{\inlineplaceholder}[1]{}
\renewcommand{\placeholderitem}[1]{}
\abstract{%
World models promise scalable robot learning by predicting how actions change the
physical world, but frontier video generators distort unfamiliar robot embodiments, lose
consistency across synchronized camera views, lack action and state interfaces, and remain
too slow for real-time control. We show that scaling causal next-frame prediction yields a
generalist world model for simulation and emergent zero-shot robot control.
We introduce Mochi 2, a 45-billion-parameter sparse
mixture-of-experts model trained on video that includes egocentric and robot video
and covers more than 70 human and robot embodiments. We train it with a pure
next-frame objective on action-free video and synchronized robot trajectories, using
structured language to specify behavior. Mochi 2 simulates supplied action trajectories
or decodes robot commands directly from backbone features with a lightweight
inverse-dynamics action head, without rendering pixels. We propose distribution-matching
self-distillation (DMSD), a joint alignment and distillation objective that transfers
privileged teacher conditioning into a few-step student for real-time inference.
Mochi 2 ranks first among nine frontier video models on WorldJudge, a blind pairwise
benchmark for bimanual robot manipulation. It tracks held-out YAM trajectories with
1.2 cm median end-effector error after two minutes of self-forced simulation.
On MolmoSpaces, Mochi 2 is the top end-to-end robot policy at 59.6\% zero-shot success,
10 points above the next learned policy and 20.6 points above the best
world action model on the leaderboard. It also controls bimanual YAM and Unitree G1 robots zero-shot across more than
70 physical tasks, without target-task demonstrations
or task- or embodiment-specific fine-tuning.
\textbf{Mochi 2 marks a zero-shot moment for robotics:} scaled next-frame prediction provides
a foundation for generalist robot simulation and control.
}
\begin{document}
\clubpenalty=10000
\widowpenalty=10000
\maketitle
\clearpage

\begin{figure}[p]
\centering
\makebox[\linewidth][c]{%
\includegraphics[width=0.94\paperwidth]{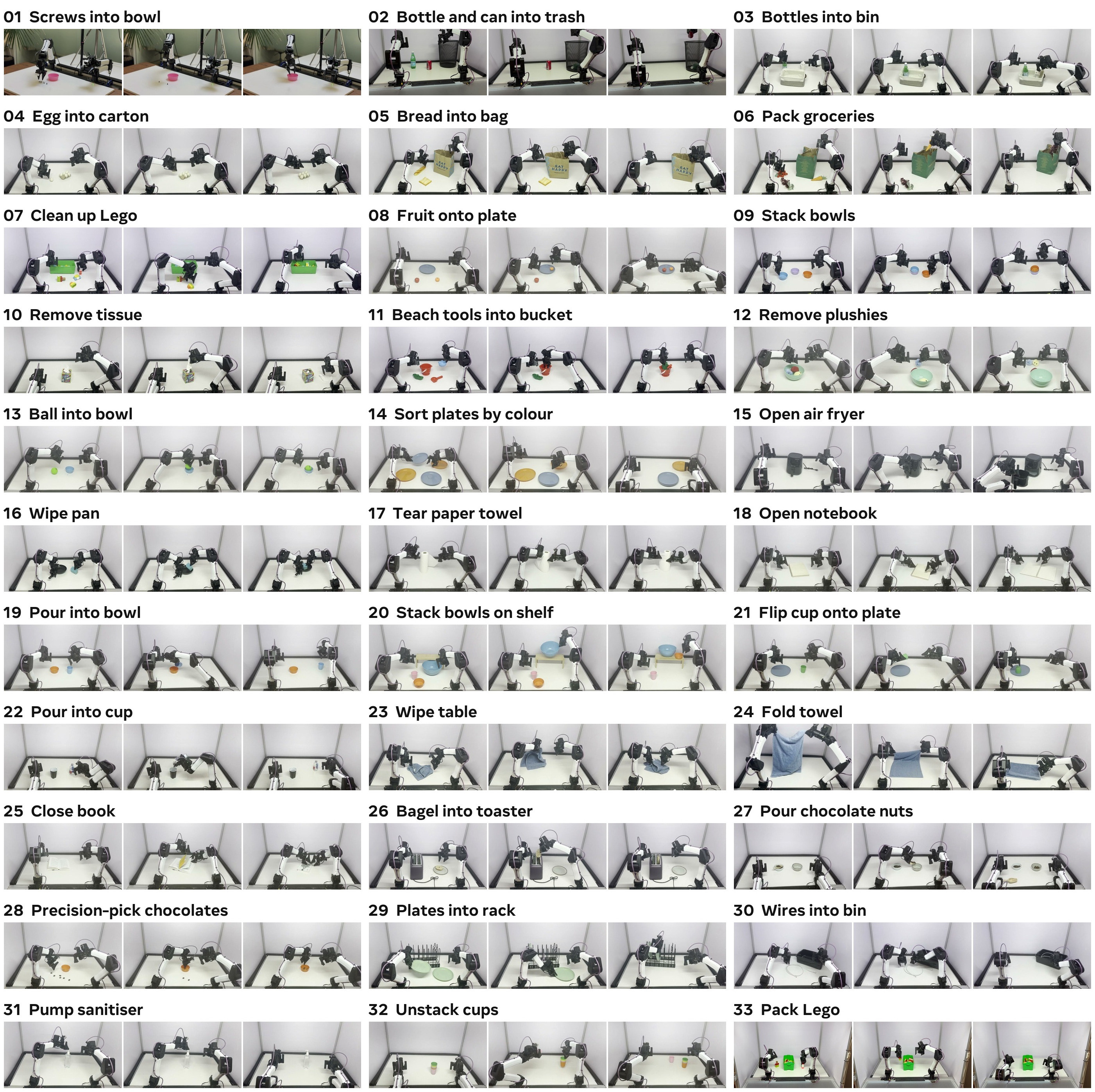}%
}
\caption{\captionlead{Mochi 2 completes 56 bimanual YAM tasks zero-shot.} The 33 displayed rollouts show early,
intermediate, and final frames from successful uncut executions. Appendix~\ref{app:yam-executions}
shows all 56 rollouts. The tasks involve rigid
and deformable objects, precision picking, opening, tool use, and long-horizon manipulation.}
\label{fig:zero-shot-skills}
\end{figure}

\begin{figure}[p]
\centering
\includegraphics[width=\linewidth]{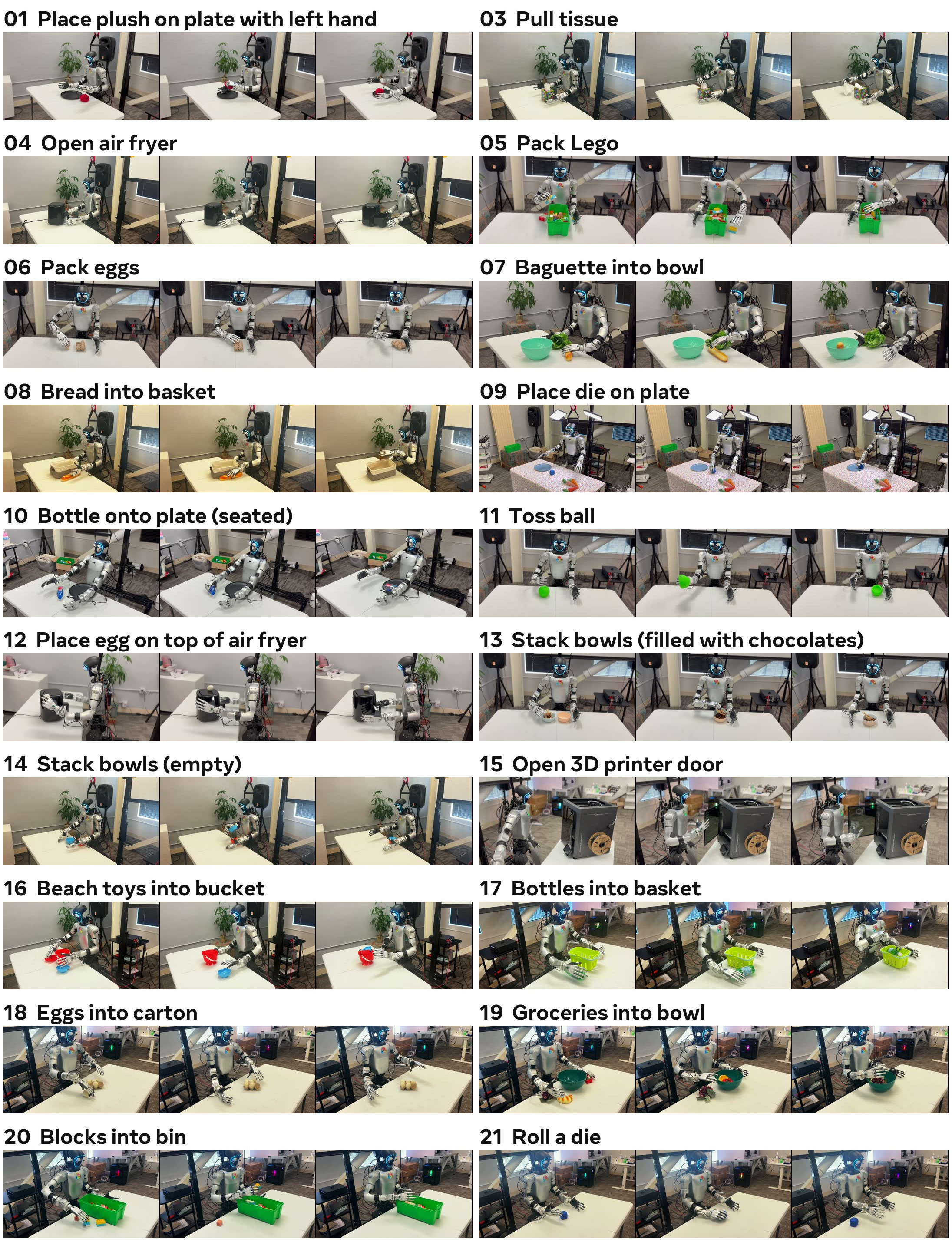}
\caption{\captionlead{Mochi 2 completes 21 Unitree G1 tasks zero-shot.} Each numbered triplet shows
early, intermediate, and final frames from a successful execution. The 20 displayed executions include
seated and standing configurations, single-arm and bimanual manipulation, and left-
and right-handed control.}
\label{fig:zero-shot-humanoid}
\end{figure}

\clearpage

\section{Introduction}
\label{sec:introduction}

Generalist robotics requires knowledge of physical interaction that can be reused across
tasks, environments, and bodies. We investigate whether this knowledge can be learned
through causal next-frame prediction, using action-free video alongside robot trajectories.
Mochi 2 uses the resulting representation to simulate actions, generate robot commands,
and estimate task progress. Its zero-shot evaluations test whether this shared physical
knowledge translates into new behavior without collecting target-task demonstrations or
fine-tuning the controller.

Physical interaction gives rise to several closely related learning problems. A policy
predicts commands that accomplish an instruction, while a forward model predicts what
those commands will cause. Inverse dynamics recovers actions from observed motion,
cross-view prediction relates different observations of an interaction, and value
prediction evaluates its outcome. These problems are often addressed with specialized
models and separately assembled training data
\citep{brohan_rt2_2023,kim_openvla_2024,hafner_dreamerv3_2025,wu_daydreamer_2022}.
Yet they depend on overlapping knowledge of objects, motion, contact, and robot embodiment.

Mochi 2 organizes these problems around causal video prediction. We train on recordings
with different combinations of language, camera views, robot state, and actions, using
the available information to predict the unfolding interaction. The resulting backbone
supports action-free generation and action-conditioned simulation, including synchronized
multi-view prediction. We train a lightweight inverse-dynamics action head and a separate
value head on frozen backbone features to recover robot commands and evaluate task progress. This
formulation brings heterogeneous physical experience into a common training objective
and reuses the learned representation across prediction, control, and evaluation.

Behavioral cloning relies on action-labeled demonstrations collected with instrumented
robots and tied to their command interfaces \citep{black_pi0_2025}.
Video-generation models use vastly diverse training data
\citep{genmo2024mochi,seedance2,cosmos3,veo31}. To turn this broader experience into robot
capabilities, we need a model that predicts physical interaction faithfully and responds
to observations and instructions fast enough for closed-loop control.

We scale this approach along three axes: the volume and diversity of physical-interaction
data, model capacity, and training compute \citep{sutton_bitterlesson_2019}.
Mochi 2 is a 45-billion-parameter sparse mixture-of-experts video model trained on
data covering more than 70 human and robot embodiments.
We introduce distribution-matching self-distillation (DMSD), an alignment method for
conditional diffusion and flow models that transfers the benefits of privileged teacher
conditioning into a student with less information. We combine this alignment with
few-step distillation and real-time inference to connect large-scale video learning
to closed-loop robot control.

Our experiments establish three results:

\begin{itemize}
\setlength{\itemsep}{3pt}
\setlength{\parskip}{0pt}
\item \textbf{Zero-shot generalization.} We specify new tasks through instructions while
keeping backbone and action-head weights fixed, without collecting target-task
demonstrations or performing task- or embodiment-specific fine-tuning.
Mochi 2 achieves 59.6\% success as an end-to-end robot policy on MolmoSpaces and performs bimanual pick-and-place in
SoftMimicGen. On physical robots, it executes 56 bimanual YAM and 21 Unitree G1 tasks
out of the box with a high success rate (Figures~\ref{fig:zero-shot-skills}
and~\ref{fig:zero-shot-humanoid}).

\item \textbf{Scaling physical prediction and action learning.} Mochi 2 ranks first
among nine frontier video models on WorldJudge. Scaling model capacity from 1.4B dense
to 45B sparse improves physical fidelity, and scaling video-pretraining compute reduces
held-out action error. Frozen Mochi 2
features match DINOv3's final action-prediction accuracy with $4.1\times$ less
teleoperation exposure.

\item \textbf{Learning through interaction.} Mochi 2 predicts the physical consequences
of robot actions, enabling policies to learn from successful and failed interactions
in imagination. We use this generated experience to adapt MolmoAct2, improving judged success
inside the learned simulator. Separately, we train a value head on frozen features to
estimate task progress and distinguish successful from failed attempts.
\end{itemize}

\FloatBarrier

\section{Scaling physical-interaction data}
\label{sec:data}

We scale the volume and diversity of physical experience by training on
human egocentric recordings, handheld gripper demonstrations, and robot trajectories.
Causal next-frame prediction lets us use recordings with or without action labels,
expanding the data available for learning across objects, environments, tasks, and
embodiments. We train Mochi 2 to predict video for every episode, with or without a robot
in view. We additionally train action conditioning on episodes whose action and
proprioception streams pass calibration and alignment checks.

\subsection{Physical-interaction data}
\label{sec:composition}

Video data supplies visual and physical diversity. Handheld and robot recordings add the pose, action, and
proprioception streams that connect that experience to control.
The corpus covers more than 70 human and robot embodiments: single-arm and bimanual
manipulators, parallel-jaw and angular grippers, three- and five-finger dexterous hands,
fixed-base and mobile humanoids, some under whole-body teleoperation, handheld grippers,
and human hands. Several robots appear with more than one end effector. Camera rigs range from a
single third-person camera to seven synchronized streams, including head, chest,
shoulder, wrist, fisheye, and stereo cameras. Episodes run from a few seconds to more than
an hour and cover pick-and-place, tool use, articulated objects, cloth and cable
manipulation, pouring, assembly, and multi-stage household chores.

\paragraph{Human egocentric video.}
First-person recordings of people performing everyday manipulation show hand--object
interaction from a head-mounted camera, sometimes paired with a wrist or third-person
view, in kitchens, workshops, offices, and outdoor settings.

\paragraph{Handheld gripper demonstrations.}
Universal Manipulation Interface (UMI) devices are handheld grippers that people operate
directly \citep{umi}, with one or two wrist cameras and an optional head camera.
They record end-effector pose and gripper
aperture without a robot body, in single-arm and bimanual configurations, and the
recorded trajectories map directly to the end-effector representation of
Section~\ref{sec:a-unified-end-effector-action-space}.

\paragraph{Robot video and teleoperation.}
Robot recordings show real robot morphology and robot-specific camera rigs in industrial,
laboratory, and domestic workspaces, and include successful and failed executions.
They provide single-camera or synchronized multi-camera video with embodiment metadata. Most
episodes come from teleoperation through leader arms or virtual-reality interfaces and
carry synchronized actions and proprioception; the remainder are video only.

\subsection{Large-scale processing}
\label{sec:data-processing}

Our large-scale data pipeline converts recordings into training clips through decode
and metadata validation, segmentation into episodes and clips, timestamp normalization,
camera and control synchronization, view-layout standardization, and hierarchical annotation.
We process the video corpus using over 100{,}000 CPU cores
in parallel, with infrastructure that monitors processing progress and failures and
retries failed jobs. When action alignment is uncertain, we keep
the video for next-frame prediction and discard the actions. When one camera stream is
corrupted, we keep the remaining views.

We remove exact duplicates and identify near duplicates by perceptual hashing and
frame-embedding similarity before assigning splits. Evaluation episodes are held out at
the level of complete recordings, so clips cut from the same source video or capture
session stay on one side of the split, and we verify that every training manifest has
zero overlap with the held-out set.

Training balances sampling across source families, task groups, task variants, and
episodes to maintain broad coverage and prevent large collections or long recordings
from dominating the training mixture.

\begin{figure}[!t]
\centering
\includegraphics[width=\linewidth]{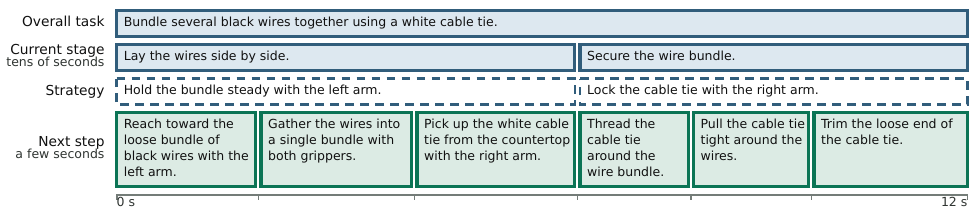}
\caption{\captionlead{Mochi 2 receives task plans at multiple temporal scales.} The
example follows a 12-second excerpt of a robot tying a wire bundle. The task remains fixed,
while the stage and strategy change as the robot moves from laying the wires side by side
to securing the bundle with a cable tie. Fine-grained steps specify the active motion.
Horizontal width encodes elapsed time, so stages and fine-grained steps can have
different durations.}
\label{fig:caption-hierarchy}
\end{figure}

\subsection{Synchronization and standardization}
\label{sec:data-synchronization}

We standardize frame rate across datasets, resampling camera frames, robot actions, and
proprioception to a common timeline and duplicating or subsampling video frames as needed.
If synchronized streams cannot be aligned reliably, we keep one video stream as
single-view data.

Large embodied corpora often contain low-frame-rate video and mistakes in demonstrations.
Rather than discard examples that still contain useful information about objects,
environments, and interactions, we label these defects in the caption and condition Mochi 2
on them. This applies the distribution-augmentation principle by pairing data with
undesirable distributional properties and labels that identify those properties
\citep{jun_distaug_2020}.

An unsuccessful action can be a poor behavior to imitate and a valuable event to predict.
By retaining failed interactions and annotating their outcomes, we train Mochi 2 on their
physical consequences as well as those of successful behavior.

Camera standardization maps each source stream to a semantic view type and target
resolution. We tile synchronized views into the training frame using a small set of
standardized layouts. Robot actions remain in their native coordinate systems until
the robot's kinematic model passes validation, after which we convert them to the unified
end-effector representation.

\subsection{Structured language conditioning}
\label{sec:hierarchical-annotation-and-control}

We render training annotations and inference prompts with the same structured caption
format. At inference time, any subset of supported fields can be provided.

Figure~\ref{fig:caption-hierarchy} shows the structured caption for a 12-second excerpt
of a wire-bundling episode. The task remains fixed across the excerpt. Stage and strategy
annotations change when the robot switches from arranging the wires to fastening them.
Fine-grained steps identify the active reach, grasp, threading, tightening, or trimming
motion and may specify which arm to use.

The structured caption expresses task intent at several levels of detail. An operator can
change the stage, strategy, or immediate motion at inference without updating controller weights.

We train Mochi 2 to follow sequences of stages and fine-grained steps, analogous to the
task structure of a behavior tree \citep{colledanchise_behavior_trees_2018}. For real-time
control, an operator can choose to provide step-by-step guidelines for the complete task
in a single prompt. Mochi 2 uses the plan together with its visual history to determine
when to advance from one step to the next. Alternatively, a high-level planner,
environmental cues, or a human oracle can determine when the controller transitions
between subtasks.

Auxiliary fields record the robot embodiment and end effector, atomic skills, objects,
workspace, background, camera layout, mistakes, and data defects. Defects include low
frame rate, simulation, idleness, and operator-marked task failure.

\FloatBarrier

\section{Mochi 2: A 45B sparse causal model unifying simulation and control}
\label{sec:mochi-2-scaling-next-frame-prediction-with-a-sparse-architecture}

Mochi 2 is a 45-billion-parameter sparse mixture-of-experts video diffusion model
\citep{ddpm,ho_videodiffusion_2022,dit} that supports video prediction,
action-conditioned simulation, and robot control through a shared causal backbone. We
train the backbone to predict latent video from observed video and fine-grained language
across action-free video and robot trajectories. For robot trajectories, we additionally condition
prediction on synchronized state and actions. At inference, we provide an action trajectory
to simulate commanded motion. For control, a lightweight generalist action head
decodes robot commands from task-conditioned backbone features without rendering RGB. A
separate value head estimates task progress and completion from the same features.

\subsection{Causal video backbone}
\label{sec:latent-video-chunks}
\label{sec:block-causal-context-and-sparse-moe}

Mochi 2 is sparse in both its weights, through a mixture-of-experts backbone, and its
attention pattern, through block-causal attention.

Prior video generators used 3D tokenizers to encode spatial and temporal structure jointly
\citep{yu_magvit_2023}. Mochi 2 uses a causal spatiotemporal VAE that compresses video into
contiguous latent chunks decodable to RGB. Diffusion operates in this compact latent space
\citep{latentdiffusion}, reducing the token sequence processed by the transformer. Tokens
attend bidirectionally within each chunk and causally across chunks, allowing a target to
use observed history and earlier predictions without accessing later targets. We use this
factorization for single-chunk image-to-video generation, long-context prediction, and
streaming control.

\begin{figure}[!t]
\centering
\begin{subfigure}[c]{0.64\linewidth}
\centering
\includegraphics[width=\linewidth]{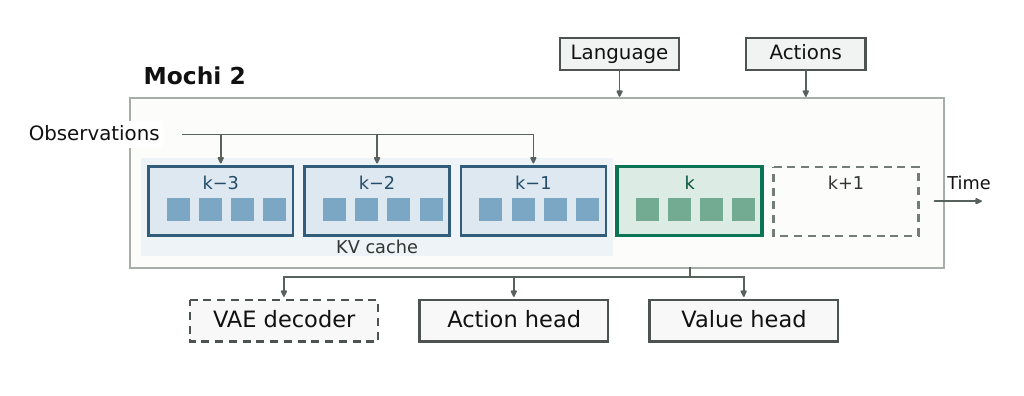}
\caption{Prediction and decoding interfaces.}
\label{fig:architecture-interfaces}
\end{subfigure}
\hfill
\begin{subfigure}[c]{0.34\linewidth}
\centering
\includegraphics[width=0.82\linewidth]{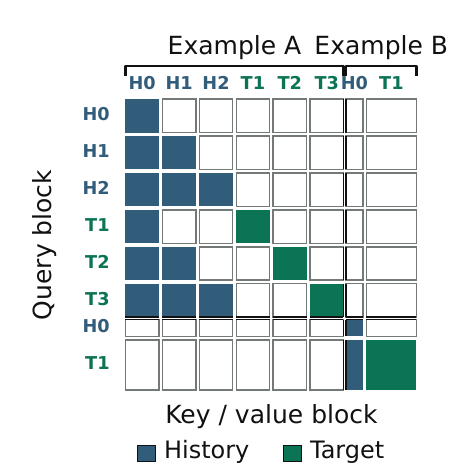}
\caption{Block-causal information flow.}
\label{fig:block-causal-attention}
\end{subfigure}
\caption{\captionlead{Mochi 2 unifies action-conditioned world modeling and robot control
in a 45B causal video model trained with next-frame prediction.}
Panel (a) shows Mochi 2 predicting a video chunk from cached observations and structured
language, with robot state and actions when available. With an action trajectory, Mochi 2
predicts the commanded robot motion and resulting scene evolution. Without future actions,
its action head decodes robot commands directly from task-conditioned backbone features,
while its value head estimates task progress and success. Blue denotes history and green
prediction targets. Panel (b) shows block-causal attention for two independent training
examples with different chunk sizes. For each query, we allow attention to tokens in its
own chunk and preceding clean history from the same example.}
\label{fig:architecture}
\end{figure}

We use rotary position embeddings (RoPE). The backbone supports variable aspect
ratios and temporal lengths. Spatiotemporal compression supports high-frame-rate video,
and training chunks range from a fraction of a second to several seconds. We train with
a variable prediction horizon.

During inference, we retain causal attention state in a KV cache and update it from new
observations without recomputing the episode history \citep{causvid,selfforcing}. Mochi 2 can
use visual context from before temporary occlusions or earlier control decisions. We vary
the prediction horizon to suit each control schedule without retraining.

We condition video prediction on structured captions encoded by a text encoder.

\subsection{Synchronized multi-view prediction}
\label{sec:synchronized-multi-view-prediction}

Mochi 2 predicts synchronized camera views jointly. We compose head, wrist, overhead,
and wide camera views into a tiled video frame. The model predicts robot pose, object
motion, and contact across cameras while preserving the geometry associated with each viewpoint. Our data
pipeline standardizes camera layouts and view identities across source datasets.

\FloatBarrier
\subsection{Cross-embodiment action interface}
\label{sec:action-representation-and-conditioning}
\label{sec:a-unified-end-effector-action-space}

Robot datasets record motion in incompatible joint coordinates and use different grippers
and dexterous hands. For validated trajectories, we use forward kinematics to map native
joint motion into a unified bimanual representation. Each arm contributes Cartesian
end-effector translation and rotation together with either a parallel-gripper target or
anatomically aligned finger targets. Presence indicators identify the arms and end-effector
controls defined for each embodiment. Native joint targets remain available for platforms
with calibrated joint-space supervision.

\begin{figure}[!t]
\centering
\includegraphics[width=\linewidth]{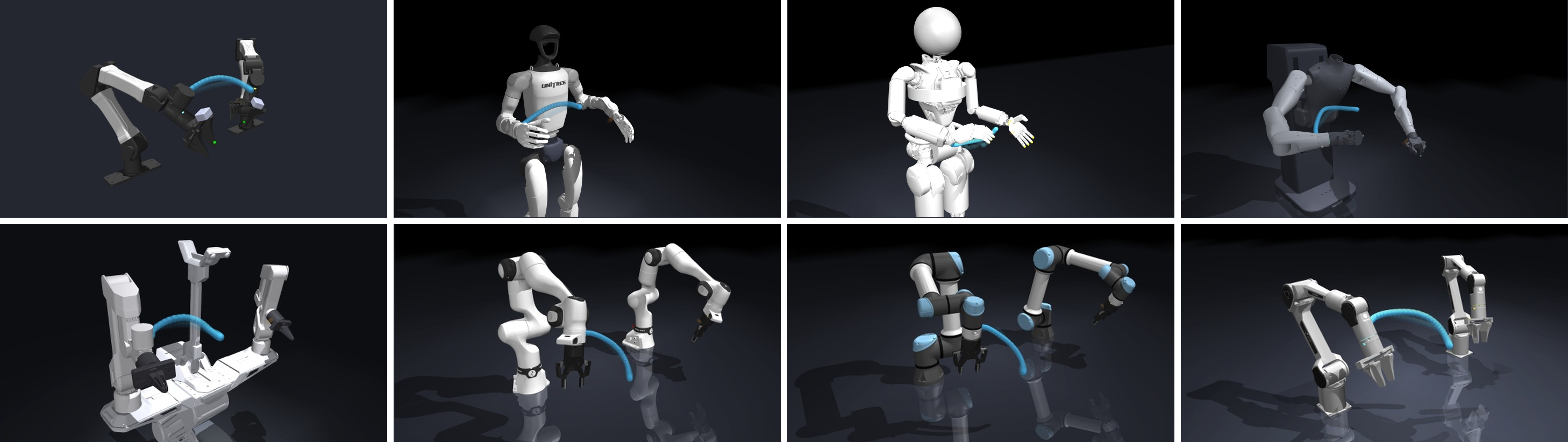}
\caption{\captionlead{The unified action interface transfers commands across robot
embodiments.} Embodiment-specific kinematics retarget a canonical end-effector trajectory
to robots with different arm geometry, reach, and end effectors.}
\label{fig:unified-action-retargeting}
\end{figure}

Actions are aligned with the video frames they cause. The same representation serves both
directions of the model: supplied actions condition video prediction, while the action
head predicts robot commands from the generated backbone features. At execution time,
embodiment-specific inverse kinematics convert unified targets into robot joint commands when
needed. Appendix~\ref{app:action-representation} gives the channel mapping and
gripper and finger normalization.

\subsection{Action-conditioned simulation and action decoding}
\label{sec:feature-space-inverse-dynamics-head}

Mochi 2 predicts visual and proprioceptive consequences from an action trajectory, or a
continuation guided by the instruction when future actions are absent. For control, the
action head reads the resulting backbone features and produces native joint targets or
unified end-effector and finger targets at the video frame rate, without decoding and
re-encoding RGB.

We freeze the video backbone when training the action and value heads. The value head
uses the same feature sequence to estimate task progress and the probability that a
trajectory completes the prompt. Sections~\ref{sec:video-prediction-and-simulation},
\ref{sec:decoding-actions-from-predicted-futures}, and~\ref{sec:zero-shot-control} evaluate
action-conditioned simulation, action decoding from video-prediction features, and their
combination in zero-shot closed-loop control, respectively.
Section~\ref{sec:decoding-reward-from-predicted-futures} evaluates value prediction.

\par\begin{samepage}
\section{Training and real-time inference}
\label{sec:training}

We train Mochi 2 at scale with a causal next-frame objective before few-step distillation.
During long-context pretraining, teacher forcing supervises multiple target chunks in
parallel, with each target conditioned on preceding ground-truth video and prevented from
accessing later chunks. Recent world models distill a pretrained bidirectional diffusion
model into a causal one \citep{causvid,selfforcing}. In Mochi 2, causal prediction shapes
representation learning throughout pretraining. Distillation subsequently accelerates this
learned predictor while preserving its causal structure. This makes causal prediction a
foundation for learning control-relevant representations, rather than an adaptation
introduced primarily to enable streaming generation.
We train Mochi 2 in three stages: single-chunk image-to-video prediction, long-context
causal prediction with optional action conditioning, and few-step distillation.
\par\end{samepage}

\subsection{Training stages}
\label{sec:progressive-training}

\paragraph{Single-chunk image-to-video prediction.}
We first train Mochi 2 to predict one latent video chunk from an initial frame.
This stage develops vision-language
alignment and synchronized multi-view generation before we increase the temporal context.
We track held-out prediction loss, instruction adherence, physical
plausibility, temporal warping, and cross-view consistency.

\paragraph{Long-context causal prediction.}
After single-chunk training, we continue pretraining on sequences from long videos and
teleoperation episodes. Mochi 2 learns to retain scene state, objects, robot morphology,
and unfinished actions across successive predictions.

During this phase, we co-train the video backbone on action-free video and robot examples
with synchronized actions and proprioception. Every example uses video as the prediction
target. We compute the flow-matching loss over the complete target video interval.

Mochi 2 supports different combinations of language, cameras, state, and action
conditioning under the same causal video objective.

\paragraph{Few-step distillation.}
We use distribution-matching self-distillation to compress the iterative flow sampler to
three to eight model evaluations.
Section~\ref{sec:distribution-matching-distillation} gives the objective and optimization
procedure.

\subsection{Causal flow-matching objective}
\label{sec:training-objective}

A training example contains observed latent video followed by one or more target latent
chunks. Each chunk may contain several synchronized camera views. The model receives the observed
history together with the language, camera identity, proprioception, and actions available
for the target interval. We corrupt target latents with Gaussian noise and train the model
to predict the velocity toward clean video.

Let $z_j$ denote a target latent chunk, $h_j=z_{<j}$ its observed and predicted causal
history, and $y_j$ the available non-video conditioning. For noise level
$\sigma\in[0,1]$ and Gaussian sample $\epsilon_j$, the linear probability path is

\begin{equation}
\label{eq:linear-flow-path}
z_{j,\sigma}=(1-\sigma)z_j+\sigma\epsilon_j.
\end{equation}

Mochi 2 minimizes the conditional flow-matching objective

\begin{equation}
\label{eq:causal-flow-matching}
\mathcal L_{\mathrm{FM}}(\theta)
=
\mathbb E\!\left[
\left\|
u_\theta(z_{j,\sigma},\sigma\mid h_j,y_j)
-(\epsilon_j-z_j)
\right\|_2^2
\right],
\end{equation}

the rectified-flow form of conditional flow matching
\citep{flowmatching,rectifiedflow}.

During teacher-forced training, each noised target attends to its permitted clean history
and its own tokens, but not to later targets \citep{dreamzero,lingbotva}. We apply the
flow-matching objective only to valid target latents, supervising target chunks in parallel
while preserving causal information flow.

\subsection{Scalable training infrastructure}
\label{sec:large-scale-training}

We train the 45B sparse MoE with hybrid sharded data parallelism \citep{fsdp} and
context parallelism. We make meticulous systems and infrastructure optimizations
to manage computation and memory for the variable video
geometries and sequence lengths in the training mixture. A custom high-performance
block-sparse attention implementation enforces causal history and example boundaries
across these geometries
(Figure~\ref{fig:block-causal-attention}).
A bounded node-local cache stages training data from
object storage, and the input pipeline prefetches the next inputs while accelerators
process the current batch. Each checkpoint records the model, optimizer, exponential
moving average, and input-pipeline progress, allowing training to resume under a different
distributed topology without replaying completed examples.

\subsection{Distribution-matching self-distillation}
\label{sec:distribution-matching-distillation}

Detailed conditioning improves instruction adherence, but producing it at inference with
an external LLM or VLM adds latency and can introduce planning errors. DALL-E~3, for
example, expands user prompts with GPT-4 before image generation to match the descriptive
captions used for training \citep{dalle3}. Robotics presents a related challenge:
$\pi_{0.7}$ collects step-level instructions through human coaching and trains a high-level
policy to provide them during autonomous execution \citep{pi07}.

Related self-distillation methods transfer verified solutions, optimized prompts, experiential context, and other
privileged information
\citep{zhao_selfdistilledreasoner_2026,ye_onpolicycontext_2026,penaloza_privilegeddistillation_2026,omar_diplo_2026}.

We propose distribution-matching self-distillation (DMSD), an alignment method for
conditional diffusion and flow models. Building on distribution matching distillation
\citep{dmd}, DMSD aligns a student distribution with a teacher distribution conditioned
on additional privileged information, transferring the resulting
instruction-following behavior into the student parameters. For each training example,
we sample inference-time conditioning $y$ and additional privileged conditioning $c$.
The frozen teacher $p_{\bar\theta}$ receives $(y,c)$, while the trainable student
$q_\vartheta$ receives $y$. DMSD minimizes the reverse KL divergence

\begin{equation}
\label{eq:dmsd-objective}
\mathcal L_{\mathrm{DMSD}}(\vartheta)
=
\mathbb E_{y,c}\!\left[
D_{\mathrm{KL}}\!\left(
q_\vartheta(z\mid y)\,\|\,p_{\bar\theta}(z\mid y,c)
\right)
\right].
\end{equation}

We randomize $y$ across the conditioning supported by the model. The student therefore
learns from richer teacher supervision without committing to one inference configuration,
and it can still use detailed conditioning when that information is available.

For a student sample $\widetilde z$, let $\widetilde z_\sigma$ denote its noised version
under the linear flow path in Equation~\ref{eq:linear-flow-path}.

The frozen teacher velocity $u_{\bar\theta}$ estimates the target distribution, while a critic
velocity $u_\psi$ tracks the evolving student distribution. We convert both velocities
into estimates of the clean student sample:

\begin{equation}
\label{eq:dmsd-clean-estimates}
\hat z_{\mathrm{teacher}}
=\widetilde z_\sigma-\sigma u_{\bar\theta}(\widetilde z_\sigma,\sigma\mid y,c),
\qquad
\hat z_{\mathrm{critic}}
=\widetilde z_\sigma-\sigma u_\psi(\widetilde z_\sigma,\sigma\mid y).
\end{equation}

For the linear flow path, their difference is proportional to the difference between the
target and student scores. The generator update is

\begin{equation}
\label{eq:dmsd-generator-update}
\nabla_\vartheta\mathcal L_{\mathrm{DMSD}}
\approx
\mathbb E\!\left[
J_\vartheta^{\mathsf T}
w_\sigma(\hat z_{\mathrm{critic}}-\hat z_{\mathrm{teacher}})
\right],
\end{equation}

where $J_\vartheta$ is the Jacobian of the student sample with respect to its parameters,
and $w_\sigma$ normalizes the update magnitude.
The critic receives $y$ and trains on stop-gradient student samples using the diffusion or
flow-matching objective of the underlying model.

DMSD is particularly well suited to image-to-video and causal world models because the
teacher and student share visual context that anchors both distributions to the same
observed scene. This common condition serves the role of the shared problem statement or
prompt prefix in language-model on-policy self-distillation
\citep{zhao_selfdistilledreasoner_2026,ye_onpolicycontext_2026}.

For Mochi 2, $z$ is a target video latent. We vary the language, visual context,
proprioception, and action information provided to the student across training examples.
The teacher receives a more informative condition for the same example, including
human-grounded caption detail, additional causal context, or additional action information.
The teacher and student initialize from the same pretrained world model. We train DMSD
jointly with few-step distillation. We discard the critic after training and retain
the student for inference.

We carefully ablate distillation design decisions, iterating with human evaluators to
develop a strong recipe.
At inference, the student generates without privileged conditioning $c$ and supports schedules
of three to eight model evaluations without retraining.

\subsection{Self-forced simulation}
\label{sec:self-forced-rollout}

Mochi 2 performs long-horizon simulation by recursively conditioning on its own generated
video. We initialize each rollout with a real camera observation, predict the next latent
video chunk under an optional action trajectory, append the prediction to the causal
history, and repeat.

Recorded actions produce a replay of a teleoperated trajectory. Actions supplied by a
policy instead create an interaction loop in which the policy acts on generated
observations and Mochi 2 simulates the resulting video and proprioceptive state.
Self-forced simulation receives no additional real observations after initialization.
This inference mode underlies the simulator experiments in
Section~\ref{sec:video-prediction-and-simulation}.

\subsection{Closed-loop control from real observations}
\label{sec:real-observation-grounded-control}
\label{sec:observation-grounding-and-causal-state}

After the robot executes an action segment, we update Mochi 2's causal history with
newly observed synchronized camera frames.
The next prediction conditions on what
occurred in the physical environment rather than on the video Mochi 2 previously
generated. This real-observation update also lets Mochi 2 respond to interventions,
including objects introduced by external actors. LingBot-VA and DreamZero use related
updates for closed-loop robot control \citep{lingbotva,dreamzero}.

Mochi 2 supports three control schedules that trade prediction horizon, inference latency,
and robot idle time. A physical platform can use synchronous, receding-horizon, or
real-time pipelined control according to its compute and timing constraints.

\begin{figure}[!t]
\centering
\resizebox{\linewidth}{!}{\begingroup
\definecolor{controlgreen}{HTML}{0B7455}
\definecolor{historyblue}{HTML}{DDE8F0}
\definecolor{historyedge}{HTML}{315D7B}
\definecolor{figureink}{HTML}{111111}
\definecolor{prefixgray}{HTML}{F1F2F2}
\begin{tikzpicture}[
  x=1.111111cm,
  y=1cm,
  font=\sffamily,
  history/.style={draw=historyedge, fill=historyblue, line width=0.60pt},
  commit/.style={draw=controlgreen, fill=controlgreen!18, line width=0.65pt},
  lookahead/.style={draw=controlgreen, fill=controlgreen!7, line width=0.65pt,
    dash pattern=on 2pt off 1.5pt},
  knownactions/.style={draw=figureink!65, fill=prefixgray, line width=0.65pt},
  flow/.style={->, >=stealth, draw=figureink, line width=0.65pt},
  horizon/.style={draw=figureink, line width=0.55pt},
  toplabel/.style={anchor=base, text=figureink, font=\fontsize{6.3}{7}\selectfont, text height=1.4ex, text depth=.2ex},
  actionlabel/.style={text=figureink, font=\fontsize{5.4}{6.2}\selectfont, scale=0.82, inner sep=0pt},
  note/.style={anchor=north, align=center, text=figureink, font=\fontsize{6}{7}\selectfont, inner sep=0pt}
]
\newcommand{\historyblocks}{%
  \node[toplabel] at (1.08,2.10) {cached video};
  \foreach \i in {0,1,2} {
    \draw[history] (0.72*\i,1.25) rectangle (0.72*\i+0.72,1.90);
  }
  \draw[flow] (2.21,1.575) -- (2.37,1.575);
}
\newcommand{\predictionhorizon}{%
  \draw[horizon] (2.42,2.05) -- (2.42,2.18) -- (4.58,2.18) -- (4.58,2.05);
  \node[toplabel] at (3.50,2.36) {prediction horizon};
}

\begin{scope}[xshift=0cm]
  \node[text=figureink, font=\small\bfseries] at (2.29,2.95) {Synchronous};
  \begin{scope}[xshift=0.80cm]
  \historyblocks
  \node[toplabel] at (2.78,2.10) {prediction};
  \draw[commit] (2.42,1.25) rectangle (3.14,1.90);
  \node[actionlabel] at (2.78,1.575) {Execute};
  \end{scope}
  \node[note] at (2.29,0.40) {wait, infer, then execute};
\end{scope}

\begin{scope}[xshift=5.611111cm]
  \node[text=figureink, font=\small\bfseries] at (2.29,2.95) {Receding Horizon};
  \historyblocks
  \predictionhorizon
  \draw[commit] (2.42,1.25) rectangle (3.14,1.90);
  \draw[lookahead] (3.14,1.25) rectangle (4.58,1.90);
  \node[actionlabel] at (2.78,1.575) {Execute};
  \draw[horizon] (3.14,1.16) -- (3.14,1.04) -- (4.58,1.04) -- (4.58,1.16);
  \node[note] at (3.86,0.94) {look-ahead};
  \node[note] at (2.29,0.40) {execute first segment, then observe};
\end{scope}

\begin{scope}[xshift=11.222222cm]
  \node[text=figureink, font=\small\bfseries] at (2.29,2.95) {Real-Time Pipeline};
  \historyblocks
  \predictionhorizon
  \draw[knownactions] (2.42,1.25) rectangle (3.14,1.90);
  \draw[commit] (3.14,1.25) rectangle (3.86,1.90);
  \draw[lookahead] (3.86,1.25) rectangle (4.58,1.90);
  \node[actionlabel, align=center] at (2.78,1.575) {known\\actions};
  \node[actionlabel] at (3.50,1.575) {Execute};
  \draw[flow] (2.78,1.19) -- (2.78,1.01);
  \node[note] at (2.60,0.94) {discard prefix};
  \draw[horizon] (3.86,1.16) -- (3.86,1.04) -- (4.58,1.04) -- (4.58,1.16);
  \node[note] at (4.22,0.94) {look-ahead};
  \node[note] at (2.29,0.40) {infer while the prefix executes};
\end{scope}
\end{tikzpicture}
\endgroup}
\caption{\captionlead{Mochi 2 supports three closed-loop control modes for different robot timing and compute constraints.}
Synchronous control waits for a prediction before executing the decoded actions.
Receding-horizon control executes a prefix before replanning, while pipelined control
overlaps prediction with queued execution. Blue boxes denote cached video, solid green boxes mark
segments whose decoded actions will execute next, and light-green dashed boxes mark
look-ahead video. Gray marks video conditioned on the known-action prefix.
}
\label{fig:inference-modes}
\end{figure}
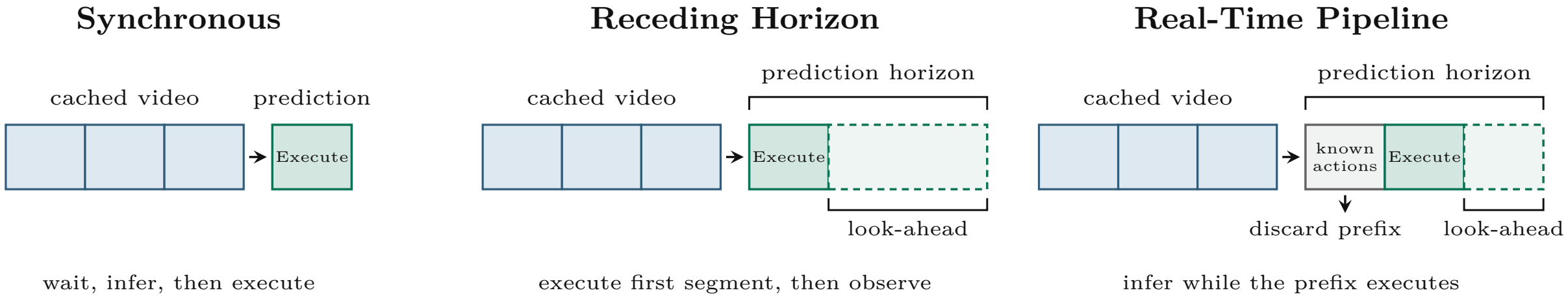

\paragraph{Synchronous control.}
The robot stops at the end of each action chunk and waits for the next model call. Mochi 2
predicts a video chunk, the action head decodes its controls, and the robot executes the
complete action chunk before inference begins again. The robot remains idle for the full
inference latency.

\paragraph{Receding-horizon control.}
Mochi 2 predicts video and actions over a horizon longer than the segment
that the robot will execute. The complete prediction lets the model look ahead at later
physical consequences and gives the action head longer-horizon context. As in model
predictive control, the controller commits only the first segment, observes the resulting
camera frames, and replans from the new observation. Extending the horizon increases
sampling cost and allocates additional inference compute to lookahead as hardware
accelerators improve.

\paragraph{Real-time pipelined control.}
While the robot executes an action segment already in its queue, Mochi 2 conditions on
those known actions and predicts video beyond the queued segment. The queued segment
forms a prefix of the prediction horizon, while the remainder provides new actions.
The action head decodes the complete action sequence from the resulting backbone
features. We discard the decoded actions corresponding to the segment already being
executed and append only the newly predicted actions to the robot queue. Continuous
execution requires inference and queueing to finish before the current segment ends.
This resembles real-time chunking (RTC), which uses inference-time action inpainting
\citep{black_rtc_2025}, and training-time RTC, which learns action-prefix conditioning
\citep{black_training_rtc_2025}. In Mochi 2, the prefix conditions video prediction,
with subsequent controls decoded from backbone features.

\begin{table}[!t]
  \centering
  \small
  \setlength{\tabcolsep}{5pt}
  \begin{tabular}{@{}lcrrc@{}}
    \toprule
    Inference & B200 & \multicolumn{1}{c}{p50 (ms)} & \multicolumn{1}{c}{Speedup} & RT pipeline \\
    configuration & GPUs & \multicolumn{1}{c}{$\downarrow$} & \multicolumn{1}{c}{$\uparrow$} & control \\
    \midrule
    Baseline (40-step bf16) & 1 & 29{,}266 & 1.0$\times$ & $\times$ \\
    + DMSD distillation & 1 & 2{,}067 & 14.2$\times$ & $\times$ \\
    + \texttt{torch.compile} & 1 & 1{,}612 & 18.2$\times$ & $\times$ \\
    + CUDA graphs, feature reuse & 1 & 1{,}560 & 18.8$\times$ & $\times$ \\
    + Network round-trip optimization & 1 & 1{,}417 & 20.7$\times$ & $\checkmark$ \\
    + MXFP8, fused kernels & 1 & 1{,}194 & 24.5$\times$ & $\checkmark$ \\
    + Context parallelism & 2 & 713 & 41.0$\times$ & $\checkmark$ \\
    + Context parallelism & 3 & 539 & 54.3$\times$ & $\checkmark$ \\
    + Context parallelism & 4 & \textbf{443} & \textbf{66.1$\times$} & $\checkmark$ \\
    \bottomrule
  \end{tabular}
  \caption{\captionlead{A 66$\times$ latency reduction enables real-time pipelined control.}
  Rows add model and systems optimizations cumulatively on NVIDIA B200 GPUs, using
  few-step inference after distillation. Reported latency combines GPU inference and
  robot-to-cloud transport. Checkmarks identify configurations whose measured p50 latency
  fits the queued-execution budget, allowing prediction to overlap execution.}
  \label{tab:end-to-end-inference-latency}
\end{table}

\subsection{Real-time inference performance}
\label{sec:real-time-inference-performance}
\label{sec:efficient-stateful-inference}

We reduce p50 latency from 29{,}266 ms to 443 ms through distillation and systems
optimization, a $66.1\times$ speedup (Table~\ref{tab:end-to-end-inference-latency}).
In this pipelined setup, Mochi 2 conditions on observed camera history
and predicts a three-second horizon while the robot executes previously queued actions.
The complete update must finish before queued execution ends, including camera capture, video
encoding and decoding, network transport, inference, and the controller stack.
We measure its two largest components: GPU inference and robot-to-cloud transport.
We benchmark each configuration after warmup on multiple NVIDIA B200 hosts, timing GPU
stages with CUDA events and measuring network transport
separately with the same request payload.

\paragraph{GPU inference.}
GPU timing covers input decoding, VAE encoding, DiT execution, and action decoding
from backbone features, without rendering RGB or including network transport.
DMSD reduces generation from 40 denoising steps to three to eight model evaluations and
incorporates classifier-free guidance into the student \citep{ho_cfg_2022}, requiring
one model call per step. Compilation, CUDA graph replay, and reuse of identical features
between updates reduce execution overhead. We also fuse adjacent operations and run
the model partially in MXFP8.
Section~\ref{sec:low-precision-action-inference} evaluates how backbone precision affects
action-prediction accuracy.

\paragraph{Network transport.}
\label{sec:robot-cloud-transport-latency}

We run inference on cloud GPUs. A CPU-only robot client captures and sends newly observed
camera frames, receives action segments, and controls the robot. Locating the GPU worker
near the robot network, maintaining a persistent tunnel, pre-encoding frame tiles, and
batching frame decoding on the GPU reduce round-trip overhead from 186 ms to 43 ms p50.

\paragraph{Context parallelism.}
Distributing the denoising backbone and VAE encoder reduces p50 latency from
1{,}194 ms on one B200 to 443 ms on four.
The short prediction horizon limits amortization of inter-GPU communication, making
scaling sublinear. At 443 ms p50, the measured components leave headroom in
the control budget for tighter closed-loop control, receding-horizon prediction, or
batching multiple robots onto the same compute.

\FloatBarrier

\section{Physical fidelity and controllability at scale}
\label{sec:physical-fidelity-at-scale}

We evaluate whether scaling next-frame prediction produces the physical fidelity required
of a world model. The experiments measure model capacity, overall generation quality,
embodiment preservation, synchronized views, control through structured prompts, and
robustness to edited observations. All experiments in this section use image-conditioned
prediction without action input.

\subsection{Frontier video comparison}
\label{sec:blind-pairwise-study}

\begin{figure}[!t]
\centering
\includegraphics[width=\linewidth]{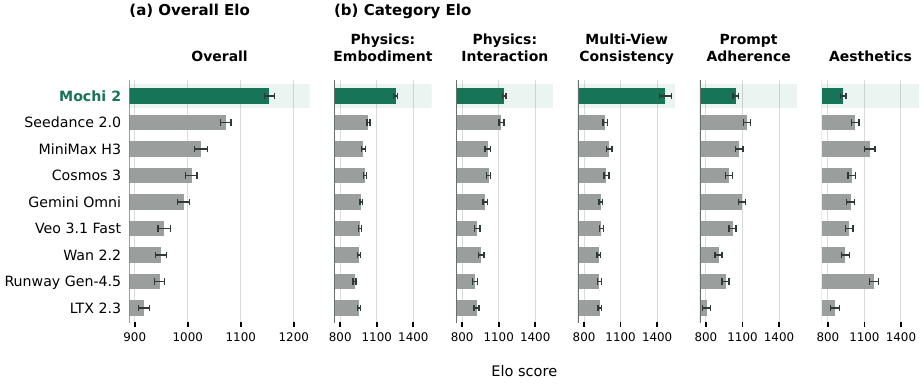}
\caption{\captionlead{Mochi 2 ranks first on WorldJudge among nine frontier video models.}
Panel (a) shows the 82.7-point overall Elo lead. Panel (b) groups ten criteria into
five categories on a shared scale: Physics: Embodiment (robot-body fidelity,
end-effector fidelity, camera stability); Physics: Interaction (object persistence,
contact mechanics, shape preservation, motion realism); Multi-View Consistency;
Prompt Adherence; and Aesthetics. The largest leads are in Multi-View Consistency and Physics:
Embodiment. Error bars show 95\% intervals.}
\label{fig:human-evaluation}
\label{fig:human-eval-overall}
\label{fig:human-eval-axes}
\end{figure}

We introduce WorldJudge, a benchmark for bimanual robot manipulation, to evaluate whether
frontier video models can generate physically plausible interaction while preserving the
task, robot embodiment, and synchronized camera views. Nine models receive the same initial
observations and instructions for 20 multi-view manipulation examples. Trained raters
compare anonymous video pairs against a real reference clip of the robot embodiment,
judging the ten criteria summarized in Figure~\ref{fig:human-evaluation}.
Appendix~\ref{app:human-study-rubric-instruction-list-and-design}
gives the task set, model pool, rubric, blinding and adjudication procedures, and rating details.

We average the ten judgments within each comparison, credit ties as one half, and fit a
Bradley--Terry model \citep{bradleyterry} to the composite outcomes. Mochi 2 ranks first at
1154 Elo, 82.7 points above Seedance 2.0. MiniMax H3 ranks third at 1025, ahead of
Cosmos 3 at 1007.
Mochi 2 ranks first on seven of the ten criteria, with
its largest advantages in multi-view consistency, camera stability, robot-body fidelity,
and end-effector fidelity. Seedance 2.0 ranks first in instruction adherence and motion
realism, while Runway Gen-4.5 ranks first in visual quality.

\FloatBarrier

\subsection{Scaling model capacity improves physical fidelity}
\label{sec:capacity-scaling}

Increasing model capacity improves the physical fidelity of generated interactions.
We train a 1.4B dense causal video model on the same data
mixture and latent space as Mochi 2's 45B sparse model. We then compare their action-free,
self-forced rollouts. Both models observe the same initial frame and recursively generate
subsequent video without additional real observations.

We evaluate 140 paired rollouts on an expanded WorldJudge set with step-by-step prompts.
Initial observations, prompts, and sampling settings are matched within each pair, and
raters apply the same ten criteria with model identity hidden. The expanded task set and
matching procedure are detailed in Appendix~\ref{app:human-study-rubric-instruction-list-and-design}.

\begin{figure}[!t]
\begin{minipage}[t]{0.54\linewidth}
\vspace{0pt}
\centering
\includegraphics[width=\linewidth]{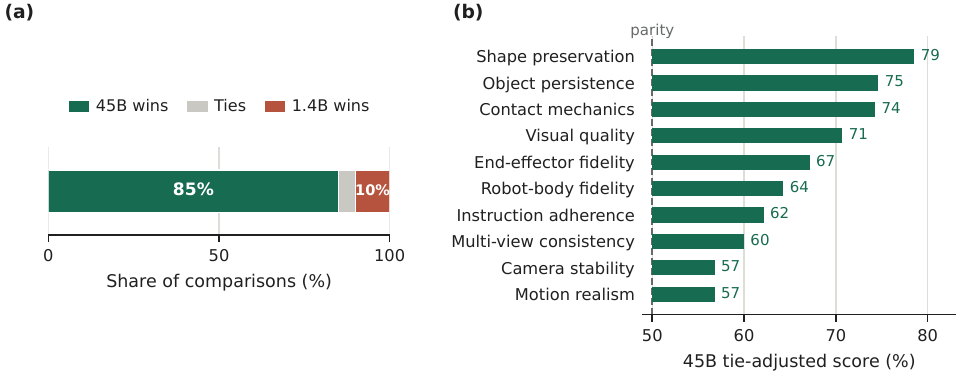}
\caption{\captionlead{Scaling world model capacity improves physical fidelity on WorldJudge.}
Panel (a) reports which model leads on the composite score. Panel (b) reports the 45B model's tie-adjusted score for each
WorldJudge criterion. A score of 50\% denotes parity.}
\label{fig:capacity-scaling}
\end{minipage}\hfill
\begin{minipage}[t]{0.43\linewidth}
\vspace{0pt}
\centering
\reportcompacttablesetup
\begin{tabular}{@{}lrr@{}}
\toprule
Annotations &
\shortstack{High noise $\downarrow$ \\ $\sigma=1.00$} &
\shortstack{Low noise $\downarrow$ \\ $\sigma=0.35$} \\
\midrule
No language & reference & reference \\
\quad + Task & $-1.59\%$ & $-0.224\%$ \\
\quad + Stage & $-2.75\%$ & $-0.269\%$ \\
\quad + Strategy & $-3.31\%$ & $-0.293\%$ \\
\quad + Next step & $-6.62\%$ & $-0.303\%$ \\
\quad + All attributes & $\mathbf{-7.85\%}$ &
  $\mathbf{-0.327\%}$ \\
\bottomrule
\end{tabular}
\captionof{table}{\captionlead{Fine-grained captions improve held-out video prediction.}
Rows add annotation groups cumulatively. Values report the relative change in
flow-matching loss from the no-language condition on 194 target chunks.}
\label{tab:caption-conditioning}
\end{minipage}
\end{figure}

The 45B model receives a higher composite score in 119 of 140 comparisons (85.0\%), as
shown in Figure~\ref{fig:capacity-scaling}. The
1.4B model leads in 14 comparisons (10.0\%), and seven comparisons tie (5.0\%). Across all
1{,}400 criterion judgments, the 45B model achieves a 66.5\% tie-adjusted composite score.
Its largest gains occur in shape preservation, object persistence, contact mechanics,
visual quality, and end-effector fidelity. These results show that Mochi 2's large, sparse
architecture substantially improves the physical and visual fidelity learned through
next-frame prediction.

\subsection{Control through structured prompts}
\label{sec:language-controllability-and-counterfactual-behavior}
\label{sec:conditioning-evaluation}

Fine-grained language lets an operator specify how a task is performed, including its
stage, strategy, and immediate next step. We measure how these execution details improve
video prediction beyond the overall task instruction.

We evaluate 194 target chunks from 40 held-out video sequences. For each chunk, we begin
with no language and cumulatively add the task, current stage, strategy, immediate next
step, and all remaining caption attributes. We hold the target video,
noise realization, and model checkpoint fixed while changing only the caption. We report
the relative change in flow-matching loss at high and low noise levels in
Table~\ref{tab:caption-conditioning}.

The complete annotation hierarchy reduces held-out loss by 7.85\% at high noise and
0.327\% at low noise, relative to no language. At high noise, adding the immediate
next step changes the cumulative reduction from 3.31\% to 6.62\%, the largest incremental
gain among the annotation groups. The larger improvements at high noise indicate that
Mochi 2 relies more strongly on language in early denoising steps.

The reduction on held-out sequences shows that Mochi 2 uses the added caption content
rather than ignoring it. It also provides quantitative evidence that the annotation
hierarchy is aligned with observable task progress and adds predictive information beyond
the task label. Because the same hierarchy serves as the inference-time prompting
interface, the result supports fine-grained control of generated rollouts.

\subsection{Qualitative results}
\label{sec:qualitative-physical-results}

\begin{figure}[p]
\centering
\includegraphics[width=0.72\linewidth,trim=0 64.8bp 0 129.6bp,clip]{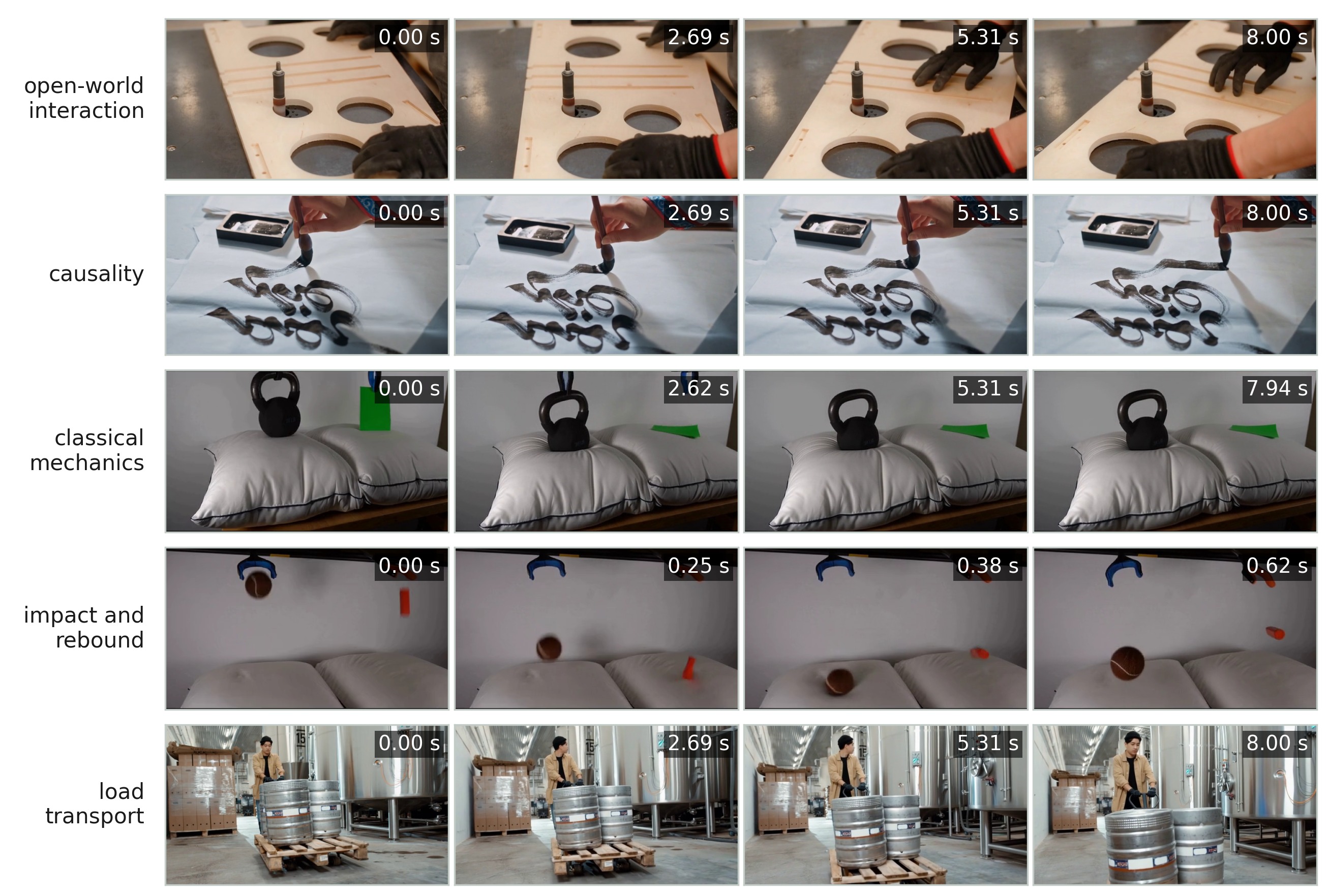}
\caption{\captionlead{Mochi 2 generates contact and deformation across physical
interactions.} The examples above illustrate objects of varying weights
(paper, a kettlebell, a ball, and a block) dropping onto two pillows and are sourced
from the Physics-IQ benchmark \citep{motamed_physicsiq_2026}.
Frames are labeled by elapsed time.}
\label{fig:physical-interactions}
\par\vspace{1.5em}
\includegraphics[width=\linewidth]{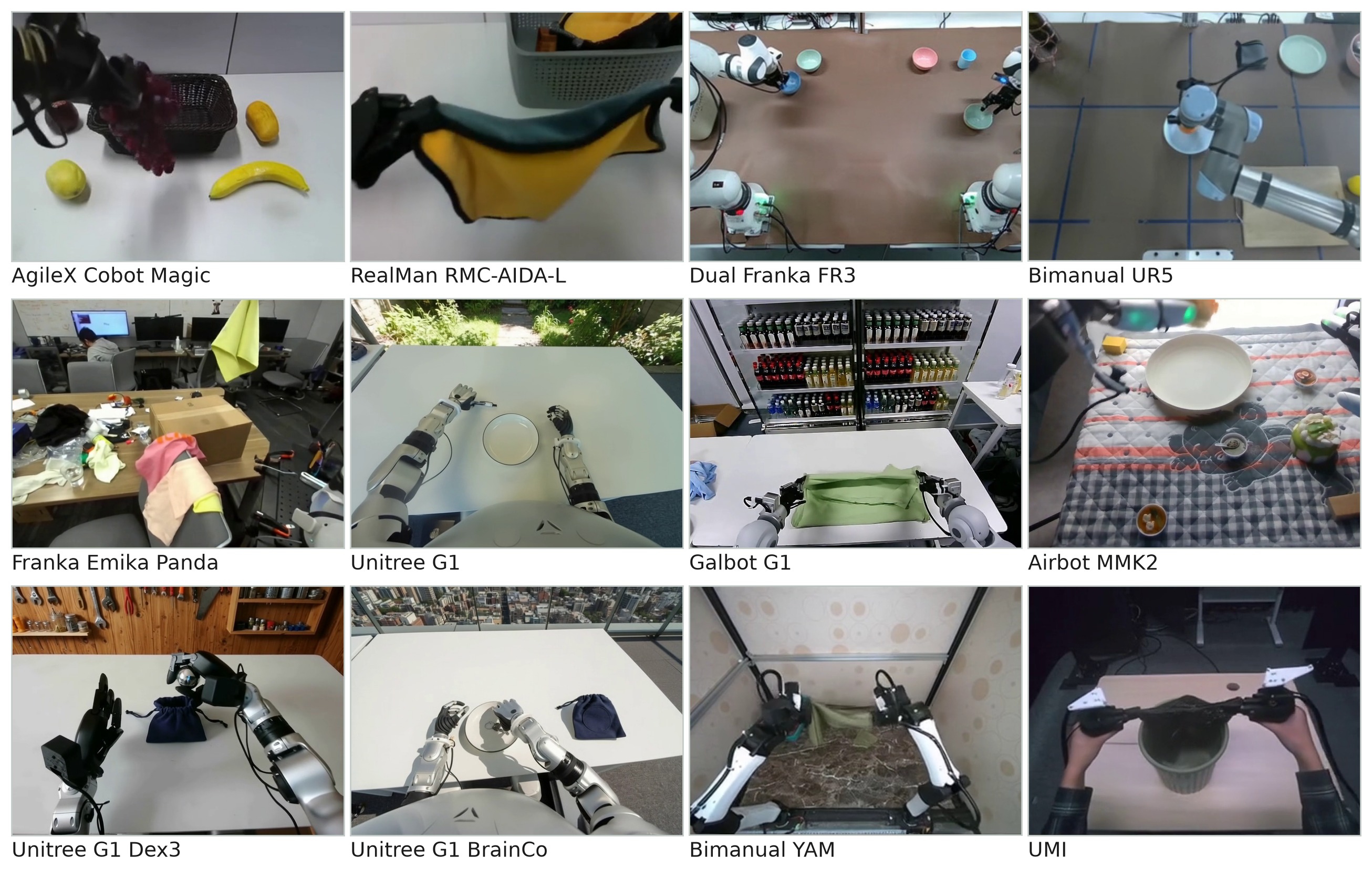}
\caption{\captionlead{Mochi 2 generates diverse robot embodiments out of the box.}
Each image is a frame from a Mochi 2-generated video initialized with an observation
sourced from publicly available robotics datasets or hardware platforms. The gallery
covers robot platforms and a handheld gripper, including industrial grippers,
bimanual arms, and humanoids with dexterous hands.}
\label{fig:embodiment-diversity}
\end{figure}

\paragraph{Physical interaction simulation.}
We evaluate Mochi 2 qualitatively on the Physics-IQ benchmark
\citep{motamed_physicsiq_2026}.
Figure~\ref{fig:physical-interactions} illustrates deformation under load, impact,
and rebound across different physical interactions.

\paragraph{Robot embodiment fidelity.}
We test Mochi 2 on initial observations sourced from publicly available robotics
datasets and hardware platforms. Figure~\ref{fig:embodiment-diversity} shows frames
from the generated rollouts, illustrating out-of-the-box support for industrial
grippers, bimanual arms, and humanoids with parallel grippers or dexterous hands.

\begin{figure}[p]
\centering
\includegraphics[width=\linewidth,height=0.39\textheight,keepaspectratio]{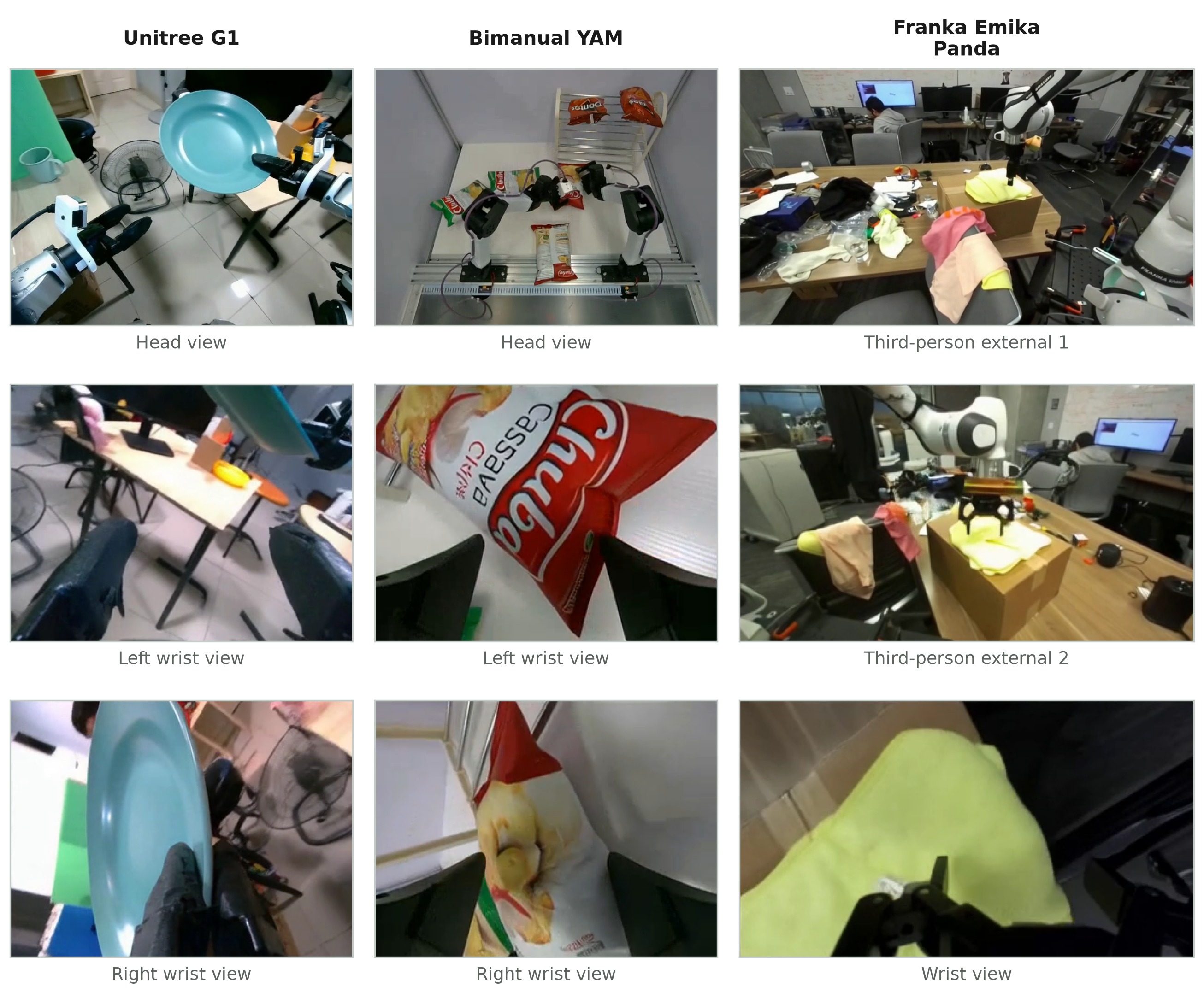}
\caption{\captionlead{Joint generation preserves consistency across camera views.}
Columns show Unitree G1, bimanual YAM, and Franka Emika Panda
at 5.5 seconds. All three views in each column are generated
jointly.}
\label{fig:multi-camera-generation}
\par\vspace{1.5em}
\includegraphics[width=\linewidth,height=0.34\textheight,keepaspectratio]{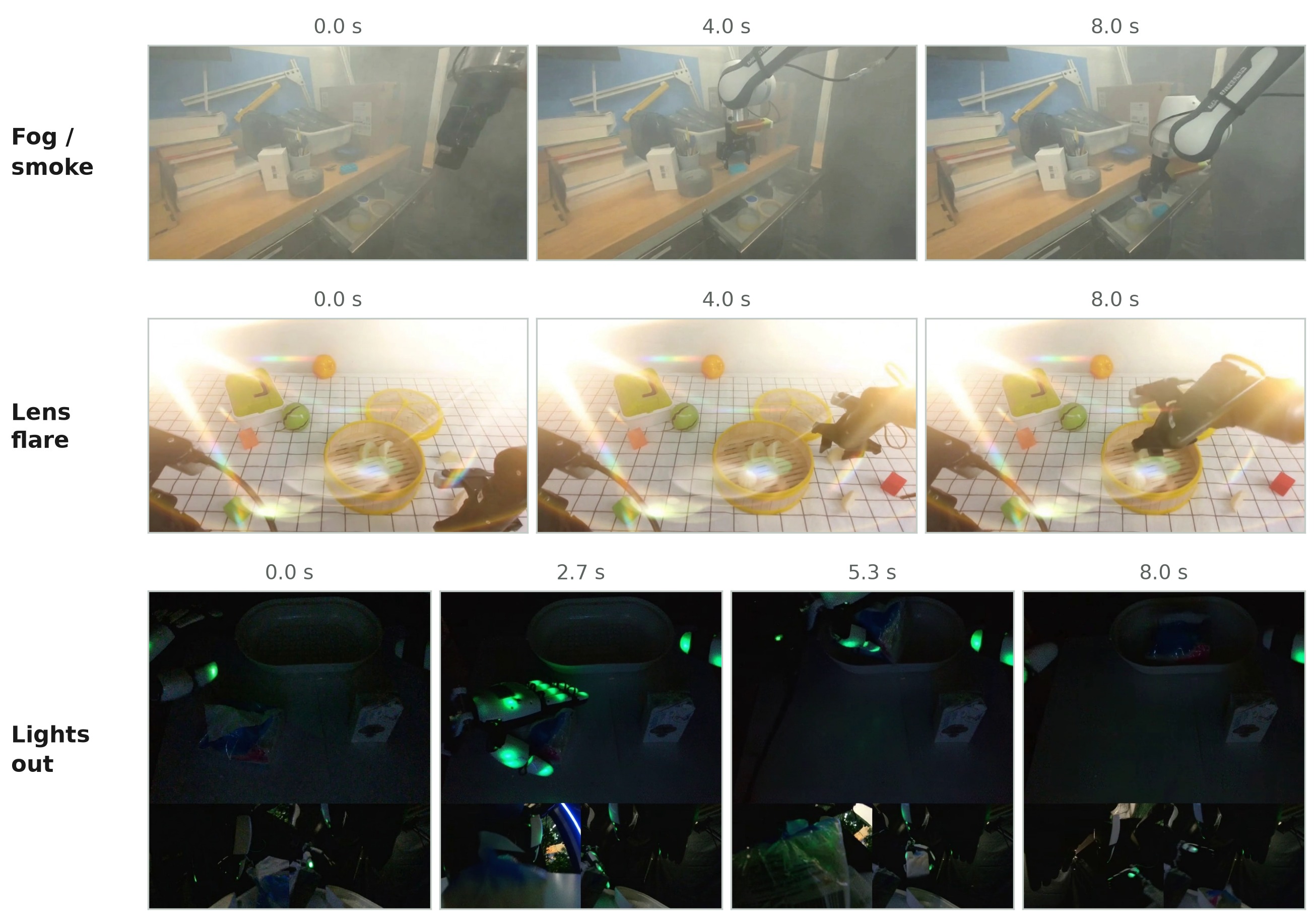}
\caption{\captionlead{Mochi 2 preserves robot morphology and task-consistent motion under
severe visual corruptions.} The three examples show fog or smoke, lens flare,
and severe darkness, from top to bottom. The first two strips sample
0, 4, and 8 seconds; lights out uses four frames at 0, 2.7, 5.3, and 8 seconds.
Fog/smoke and lens flare show only the head views. All rollouts start from edited observations.}
\label{fig:edited-observations}
\end{figure}

\paragraph{Synchronized multi-view prediction.}
We jointly generate the camera views for each time step and evaluate three rollouts that
vary in camera count and tile layout. In Figure~\ref{fig:multi-camera-generation}, the
generated views agree on object identity, gripper state, and contact timing throughout
each rollout.

\paragraph{Edited observations.}
Mochi 2 learns from a broad range of video data, including robot and egocentric human video. We use
Nano Banana \citep{nano_banana_2025} to edit real starting frames from open and licensed
robot datasets, simulating fog or smoke, lens flare, and severe
darkness. Mochi 2 receives only the edited frame and task prompt, without
condition-specific training. The rollouts in Figure~\ref{fig:edited-observations}
preserve the robot morphology and edited visual condition while generating
task-consistent motion.

\section{Mochi 2 as a simulator}
\label{sec:video-prediction-and-simulation}

A useful robot simulator must reproduce observed dynamics under recorded actions, remain
stable when generated video becomes its own history, respond to action interventions, and
interpret a common action representation across robot embodiments. We evaluate these
capabilities through trajectory replay, contact timing, long-horizon visual stability,
and counterfactual interventions.

For the trajectory and contact experiments, we hold out episodes of bimanual YAM
teleoperation. Each episode contains synchronized camera video, robot actions, and joint
states. Given the first frame and the teleoperator's subsequent actions, Mochi~2 simulates
the resulting robot motion and scene evolution in imagination. We compare the generated
video with the time-aligned recording.

\subsection{Trajectory replay}
\label{sec:transition-fidelity}

\begin{figure}[!t]
\centering
\begin{minipage}[c]{0.46\linewidth}
\includegraphics[width=\linewidth]{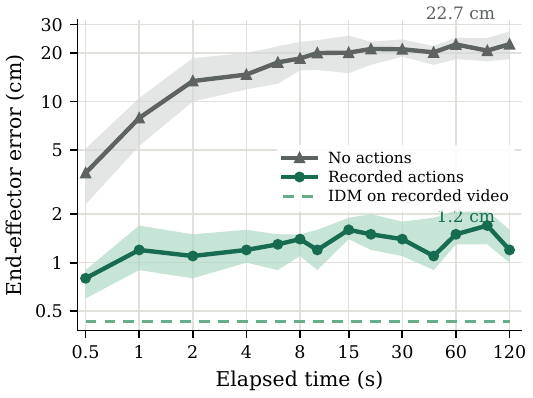}
\end{minipage}\hfill
\begin{minipage}[c]{0.50\linewidth}
\caption{\captionlead{Mochi~2 simulates commanded bimanual motion with 1.2~cm
end-effector error after two minutes.} Without action conditioning, error reaches
22.7~cm. Curves show medians and 95\% intervals over 40 held-out YAM teleoperation
episodes. The dashed line marks inverse-dynamics error on recorded video.}
\label{fig:transition-fidelity}
\end{minipage}
\end{figure}

\paragraph{End-effector trajectory tracking.}
We evaluate trajectory tracking on 40 held-out YAM teleoperation episodes, simulating
120 seconds for each episode. The action head estimates
both end-effector positions from every generated chunk. We compare these estimates with
the positions recorded during teleoperation.

To measure error introduced by the action head, we apply it to recorded video.
Its median end-effector error is 0.432~cm on 40 video segments sampled from held-out
YAM teleoperation episodes. We use this value as the recorded-video reference.

Median per-chunk error remains between 0.8 and 1.7~cm throughout the two-minute rollout
(Figure~\ref{fig:transition-fidelity}).
At 120 seconds, action conditioning reduces error from 22.7~cm without actions to 1.2~cm.
Mochi~2 uses the supplied actions to reproduce the recorded
motion of both robot arms over the complete rollout.

\paragraph{Contact timing.}
Long-horizon robot trajectories contain extended periods of free-space motion punctuated
by brief contacts with objects. These contacts require precise motion and often determine
whether a manipulation succeeds. For policies trained in imagination, the simulated
outcome at each contact provides a learning signal for grasping and manipulation.

We evaluate contact timing on 70 held-out YAM teleoperation episodes using one video
segment per episode. A heuristic estimates when the gripper closes and contacts an object
from YAM actions and states. The same contact detection heuristic processes the recorded
teleoperation trajectory and Mochi~2's self-forced rollout. For the generated rollout,
the heuristic uses actions and states predicted by the YAM action head. The
recorded trajectories contain 119 detected contact events.

Mochi~2 reproduces 94 of the 119 recorded events, misses 25, and generates six events
without a recorded match. As a chance baseline, 1{,}000 random pairings of generated and
recorded contact sequences yield at most 41 matches, compared with 94 for corresponding
episodes. For matched events, the median onset error is 0.125~s on both generated and
recorded video. At the ninetieth percentile, the onset error is 0.794~s for generated
video and 0.375~s for recorded video.

\paragraph{Long-horizon visual stability.}
Self-forced simulation uses each generated chunk as visual history for the next prediction,
allowing Mochi~2 to simulate minutes of robot interaction without new observations. We
evaluate long-horizon visual stability on 16 DROID teleoperation episodes with paired
Mochi~2 and CTRL-World rollouts. We provide both models with the recorded multi-view
observation and action trajectory, then generate for four minutes.

We sample the head-camera view at 1.875~Hz. For each grayscale frame $I$, we subtract the
image mean, apply a two-dimensional Hann window $w$, and compute the Fourier power
$P_I(\rho)=\lvert\mathcal{F}(w\odot(I-\bar I))\rvert^2$ at radial spatial frequency $\rho$,
expressed as a fraction of the Nyquist frequency. We define picture sharpness as
\begin{equation}
S(I)=\frac{\sum_{\rho\geq 0.25}P_I(\rho)}{\sum_{\rho>0}P_I(\rho)}.
\label{eq:picture-sharpness}
\end{equation}
For the first 30 seconds, we divide the generated-frame score by the score of the
corresponding recorded frame. After the generated and recorded trajectories diverge, we
divide by the mean sharpness of the recorded episode. Relative sharpness of 1.0 therefore
matches the high-frequency image content of recorded video.
Before scoring, we deterministically compose CTRL-World's separate camera streams into
the same multi-view layout produced by Mochi~2. The CTRL-World rollouts use the officially
released checkpoint at 10{,}000 training steps.

\begin{figure}[!t]
\centering
\begin{subfigure}[c]{0.56\linewidth}
\centering
\includegraphics[width=\linewidth]{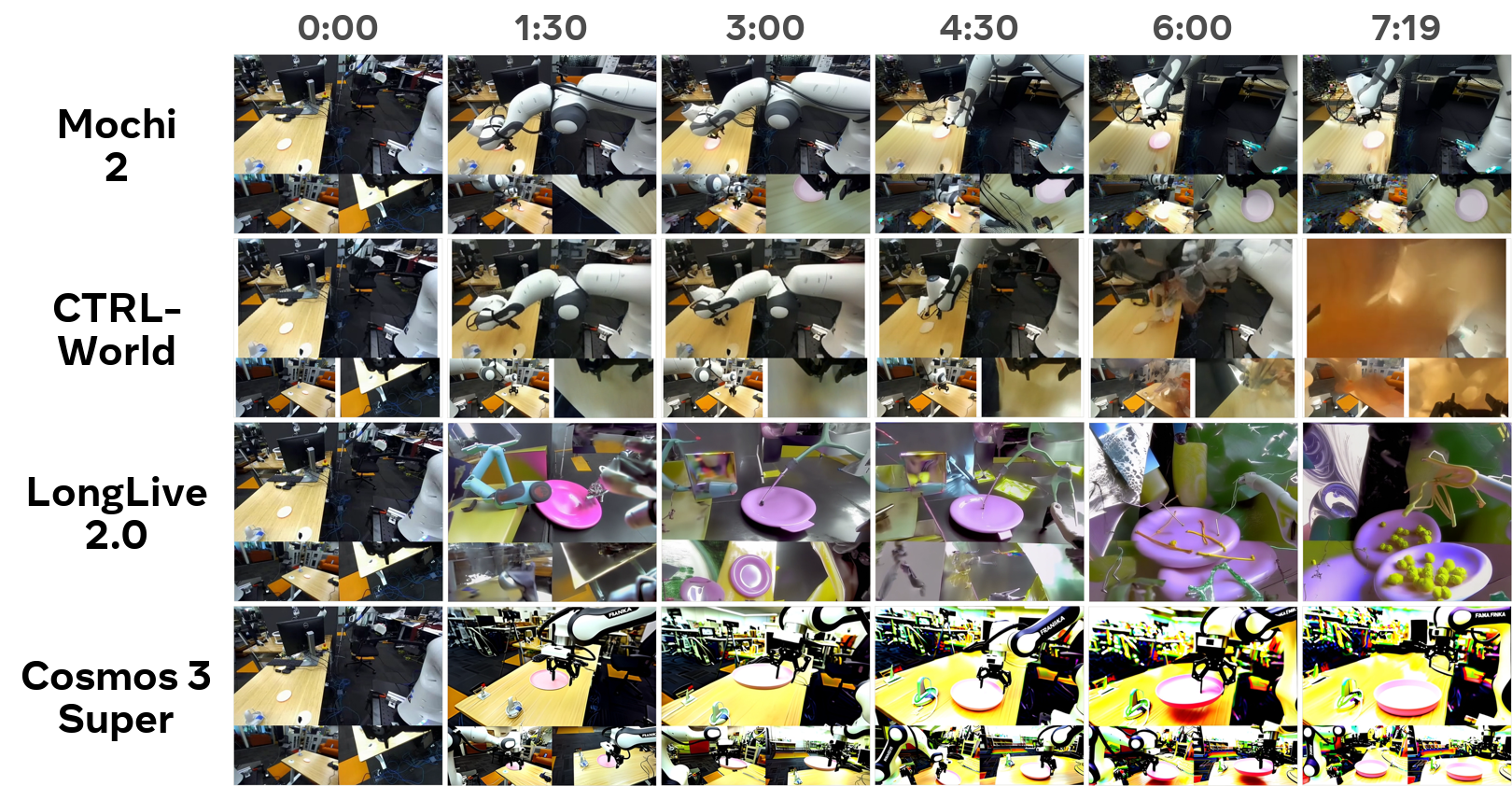}
\caption{Mochi~2 preserves the recorded DROID scene across the complete 7:19 rollout. Each
row contains one model, and columns mark matched elapsed times. Mochi~2 and CTRL-World
receive the recorded actions, while LongLive~2.0 and Cosmos~3 Super receive the episode
instruction.}
\end{subfigure}
\hfill
\begin{subfigure}[c]{0.41\linewidth}
\centering
\includegraphics[width=\linewidth]{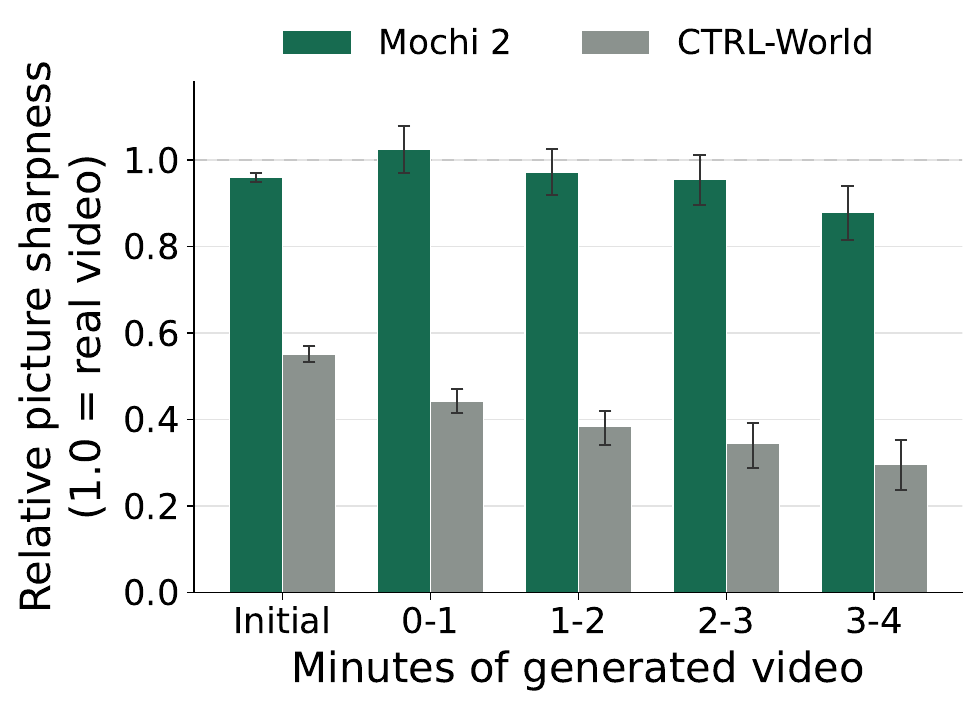}
\caption{Relative image sharpness over 16 paired, four-minute DROID rollouts. Each bar
reports an elapsed-time interval averaged with equal weight per episode. Error bars show
95\% confidence intervals across episodes.}
\end{subfigure}
\caption{\captionlead{Mochi~2 preserves scene identity and image detail through
multi-minute self-forced simulation.} Panel~(a) shows a qualitative rollout alongside
CTRL-World \citep{ctrlworld}, LongLive~2.0 \citep{longlive2}, and Cosmos~3 Super
\citep{cosmos3}. Panel~(b) compares Mochi~2 and CTRL-World under the same recorded actions.
}
\label{fig:long-horizon-rollouts}
\end{figure}

Mochi~2 retains 0.878 relative sharpness from three to four minutes, compared with 0.296
for CTRL-World, a paired difference of 0.581. All 16 CTRL-World rollouts eventually
collapse. Figure~\ref{fig:long-horizon-rollouts} shows how the long-horizon baselines
degrade in distinct ways: CTRL-World becomes blurry, LongLive~2.0 progressively
oversmooths textures and abstracts the scene's colors, and Cosmos~3 Super becomes heavily
oversaturated. Mochi~2 preserves the DROID scene and its image detail through 7:19.

\subsection{Counterfactual simulation}

Using a world model for policy evaluation or reinforcement learning requires it to
simulate actions that do not progress the task. Teleoperators primarily record
goal-directed behavior, while learned policies can reverse course, overshoot, release an
object, or otherwise depart from a successful demonstration. We test whether Mochi~2
simulates these counterfactual actions rather than reverting to scene-typical motion.

The evaluation covers 50 held-out teleoperation episodes from bimanual YAM and handheld
UMI action spaces, with one video segment per episode. For each segment, we hold the
initial frame and sampling noise fixed. Four intervention conditions omit the recorded
action trajectory, reverse it in time, scale its displacement by 0.5$\times$ or
2.0$\times$, or substitute a trajectory from another episode. We measure directional
agreement using cosine similarity between optical-flow fields and compare generated
displacement with the unscaled prediction.

Under time reversal, the generated optical flow reaches 0.430 cosine similarity with the
time-reversed recorded flow, compared with 0.003 without action conditioning. Relative to
the action-free rollout, reversed actions reduce PSNR to the recorded-action prediction
by a further 1.26~dB.

At 0.5$\times$ and 2.0$\times$ command scales, Mochi~2 generates 0.456$\times$ and
1.713$\times$ the displacement of the unscaled prediction, respectively.

With an action trajectory from a different episode, the generated optical flow has 0.547
cosine similarity with the rollout generated from that trajectory in its original
episode, but 0.021 with the recorded motion of the episode supplying the initial frame.
Across these paired interventions, Mochi~2 follows the supplied action instead of
replaying scene-typical motion.

\begin{figure}[!ht]
\centering
\includegraphics[width=\linewidth]{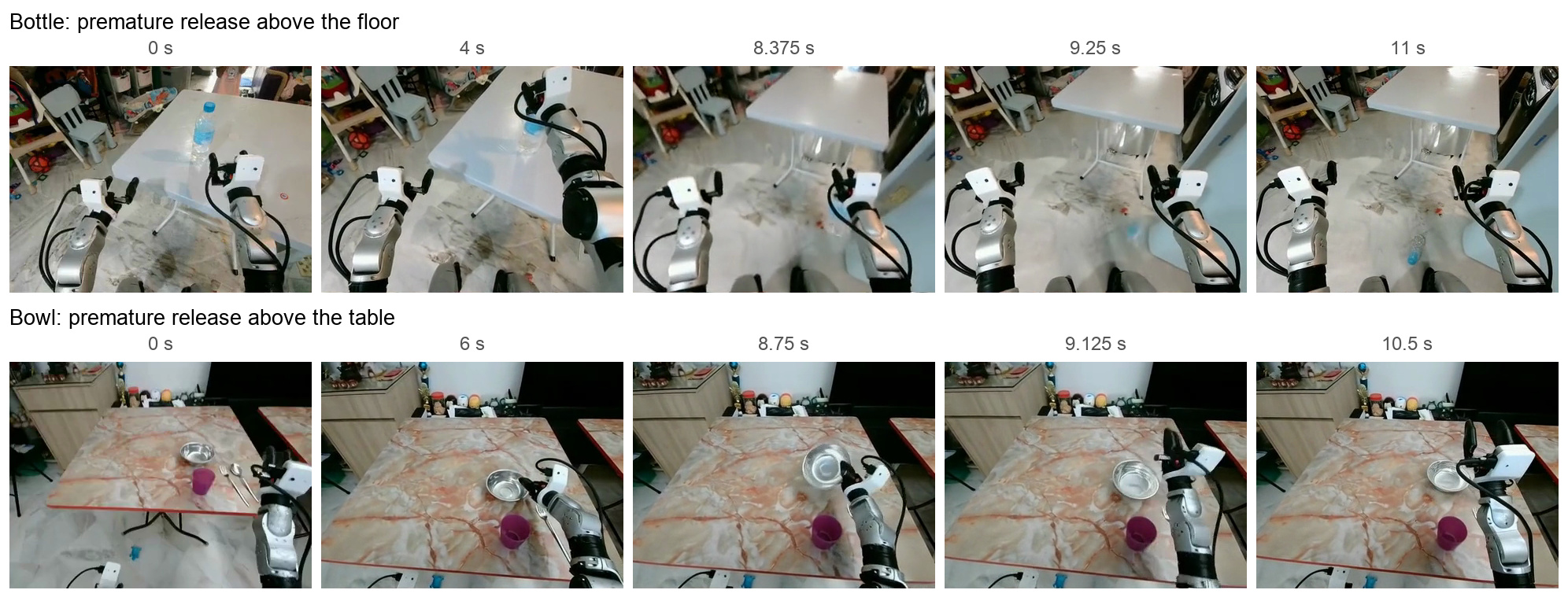}
\caption{\captionlead{Mochi 2 simulates counterfactual failures following premature gripper opening.}
We alter the action trajectory to release a grasped object before placement.
The generated bottle falls to the floor, while the bowl drops back onto the tabletop.
Rows show head-view crops from two rollouts, with elapsed time labeled above each frame.}
\label{fig:counterfactual-gripper-release}
\end{figure}

\paragraph{Simulating manipulation failures.}
Policy evaluation and improvement require a world model to predict the consequences
of suboptimal actions, including failures that a demonstrator would try to avoid.
We intervene on the gripper command after the robot grasps an object and withdraws,
opening the gripper before the object reaches a suitable placement location.
In the two generated rollouts in Figure~\ref{fig:counterfactual-gripper-release},
the water bottle falls to the floor and the bowl drops back onto the table.
These action interventions test whether Mochi~2 simulates loss of support and the
resulting object motion, rather than completing the intended placement despite the
premature release. The examples illustrate the failure simulation needed to learn
from unsuccessful interactions in imagination.

\subsection{Policy improvement in imagination}
\label{sec:policy-improvement-in-imagination}

A central promise of action-conditioned world models is iterative policy improvement
without further interaction with the physical environment
\citep{sutton_dyna_1991,hafner_dreamer_2020,wu_daydreamer_2022,yang_unisim_2023,hafner_dreamer4_2025}.
Simulation avoids robot wear and hardware risk, supports immediate resets, and permits
paired trials from identical initial states. It can therefore provide successful and
failed interactions for policy learning at substantially lower marginal cost than
collecting new robot trajectories.

Classical learned dynamics models often operate on compact state vectors. These models
support planning, but they do not produce the camera observations consumed by modern
visual robot policies. Pixel-space simulators provide the required observation interface,
but policy learning also requires them to preserve robot morphology, object state,
contact, and causal response throughout closed-loop interaction. The physical-fidelity
results in Section~\ref{sec:physical-fidelity-at-scale} and the trajectory, contact, and
long-horizon evaluations above show that Mochi~2 maintains these properties over generated
video. At this level of fidelity, a scaled video world model and an adaptable VLA can form
a complete policy-improvement loop in pixel space.

We test this use case by adapting an open-source VLA policy, MolmoAct2
\citep{molmoact2}, entirely through interaction with Mochi~2 on 40 bimanual YAM tasks.
Each rollout begins from a real initial observation drawn from the open bimanual-YAM data
released with MolmoAct2. At control step $t$, the policy receives the task instruction,
synchronized camera observations, and proprioception, then predicts an action chunk. We
map the action into Mochi~2's unified end-effector representation. Mochi~2 generates the
next video chunk and predicts the next proprioceptive state. These outputs become the
policy observation at step $t+1$. After the initial frame, every rollout is self-forced
and receives no additional real observations.

The policy receives the task instruction. Mochi~2 receives the policy actions together
with a generic description of the scene and robot embodiment, but not the task
instruction. The simulated outcome must therefore follow from the policy actions and
scene dynamics rather than direct language conditioning on the task goal.

We generate four rollouts for each task, yielding 160 imagined trajectories. Gemini 3.5
Flash \citep{gemini35flash} evaluates task completion and ranks the four trajectories
within each task. We convert each within-task ranking into a trajectory advantage and
fine-tune MolmoAct2 for 100 steps with advantage conditioning on successful and
unsuccessful imagined interactions.

Judged success on the 40-task in-imagination evaluation rises from 45\% before adaptation
to 55\% after adaptation. This 10-point gain shows that self-forced interaction with
Mochi~2 provides a training signal that improves an open-source VLA policy entirely inside
the learned simulator.

\section{Action decoding from causal video features}
\label{sec:decoding-actions-from-predicted-futures}

Mochi 2 can improve an external policy by generating its training experience. Its
prediction features also support a more direct route to control: decoding robot commands
during generation. We evaluate causal next-frame prediction as an objective for learning
representations of robot action. Mochi 2 learns to predict video in latent space, with actions supplied
only as optional inputs during long-context causal prediction. No action-prediction loss
updates the video backbone. We freeze the backbone and train lightweight inverse-dynamics
action heads to recover recorded robot commands from its features. Held-out action error
measures how well these features support action learning as we vary video-pretraining
duration, input representation, transformer depth, denoising noise, and backbone precision.

\subsection{Scaling video-pretraining compute improves action prediction}
\label{sec:action-relevant-representations-emerge}

Increasing video-pretraining compute improves action prediction from frozen backbone
features. We select seven checkpoints from the long-context causal prediction stage described in
Section~\ref{sec:progressive-training}, after different amounts of video-prediction
training. Each action head uses bimanual YAM demonstrations and features from a common
transformer layer. Within this comparison, we hold action-head architecture, training
and evaluation data, target actions, optimizer, random seed, and head-training duration
fixed. We exclude incomplete head-training runs.

We evaluate bimanual YAM action prediction using a fixed held-out subset, with no common
video segments between training and evaluation. We measure mean absolute
error (MAE) over fourteen action channels after mapping each channel's first and
ninety-ninth training percentiles to $-1$ and $+1$. This metric compares predicted and
recorded action vectors directly.

Held-out error falls across all seven checkpoints as video pretraining increases
(Figure~\ref{fig:idm-backbone-emergence}). We normalize compute during this training phase so that the
earliest checkpoint is 1$\times$. Error decreases from 0.0392 at 1$\times$ to 0.0338 at
3.33$\times$, a 13.8\% reduction.

Longer video pretraining makes robot commands more accurately predictable from backbone
features without increasing the action head's supervision or training budget.

\FloatBarrier
\subsection{Action-learning efficiency by input representation}
\label{sec:representation-choice-learning-speed-and-final-accuracy}

We compare action heads that read VAE latents, DINOv3 image features, or Mochi 2
backbone features. Every model receives the same causal
video context through the target segment and the robot state immediately before that segment.
The VAE model receives
the context latents directly. The DINOv3 model decodes those latents and processes the resulting
frames with a frozen DINOv3 ViT-L/16 encoder
\citep{simeoni_dinov3_2025}.

Within this comparison, we hold action-head architecture, training and evaluation data,
target actions, optimizer, random seed, and training budget fixed. All three models
complete a 113-hour recorded-teleoperation budget, with no common video segments between
training and evaluation. We use the normalized action MAE defined in
Section~\ref{sec:action-relevant-representations-emerge}.

\begin{figure}[!t]
\centering
\begin{minipage}[t]{0.48\linewidth}
\centering
\includegraphics[width=\linewidth]{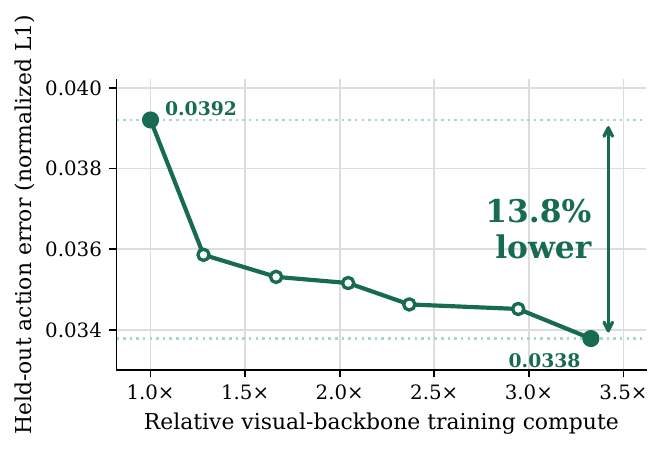}
\captionof{figure}{\captionlead{More video pretraining reduces held-out action error.}
Compute is relative to the earliest checkpoint in the long-context causal prediction phase.
Error is normalized action MAE.}
\label{fig:idm-backbone-emergence}
\end{minipage}
\hfill
\begin{minipage}[t]{0.48\linewidth}
\centering
\includegraphics[width=\linewidth]{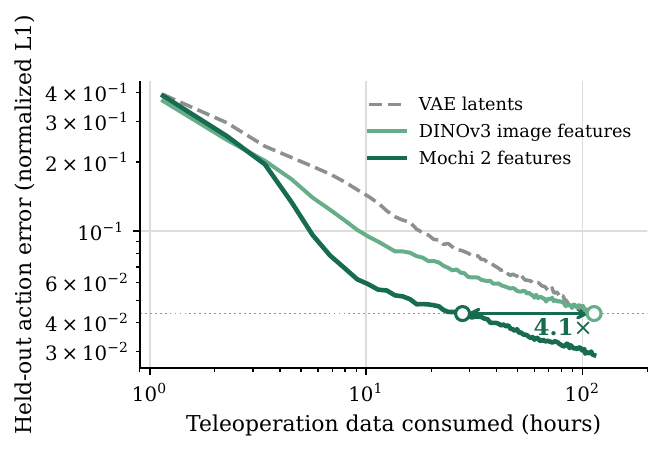}
\captionof{figure}{\captionlead{Frozen Mochi 2 features enable faster and more accurate
action learning than DINOv3 image features or VAE latents.}
Curves show normalized action MAE against hours of recorded teleoperation seen during training.}
\label{fig:idm-representation-convergence}
\end{minipage}
\end{figure}

Action heads learn faster and reach lower error from frozen Mochi 2 features
than from DINOv3 image features or VAE latents. The model trained on Mochi 2 features reaches
DINOv3's final accuracy after training on 28 hours of teleoperation data, compared with
113 hours for DINOv3 (Figure~\ref{fig:idm-representation-convergence}), a $4.1\times$
reduction in data exposure. These hours measure recorded teleoperation, not training
runtime. The runs do not repeat video segments, and their mean example exposure rates
differ by less than 0.01\%.

After training on 113 hours of teleoperation, the Mochi 2 feature model reaches 0.0290 held-out error,
compared with 0.0439 for DINOv3 and 0.0435 for VAE latents. Mochi 2 reduces error by
34.1\% relative to DINOv3 and 33.4\% relative to VAE latents.

Mochi 2's features contain no additional observed information beyond the VAE latents
from which they are computed. Video pretraining transforms that information into a
representation from which the action head learns with substantially less robot data and
converges to lower error. Together with the checkpoint comparison, these gains support
causal next-frame prediction as a scalable objective for learning control representations
from cross-embodiment and action-free video, without an action-prediction loss on the backbone.

During control, the action head uses
features already computed during video generation. The DINOv3
comparison instead requires decoding the video latents into pixels and applying a
separate image encoder. Both VAE-latent and Mochi 2 feature heads avoid that additional
image-processing path.

\subsection{Action decoding by transformer depth and noise}
\label{sec:where-action-relevant-information-is-encoded}

We use two controlled sweeps to locate action-relevant information in Mochi~2's backbone
and test its stability during denoising. We vary the transformer depth read by the action
head and the target-chunk noise level.

\subsubsection{Transformer depth}
\label{sec:idm-network-depth}

We train five action heads on features from five transformer depths in a frozen
Mochi 2 checkpoint, spanning shallow through deep layers of the network.
We hold action-head architecture, training and evaluation data,
target actions, optimizer, random seed, and head-training duration fixed across depths.
We report each run's best validation MAE using the action-channel normalization defined
in Section~\ref{sec:action-relevant-representations-emerge}.

Validation error is lowest at middle depths (Figure~\ref{fig:idm-layer-sweep}). Error falls from
0.0639 at the shallowest measured depth to 0.0401 in the middle of the network, a 37\%
reduction. The two middle-depth heads differ by less than 1\%, while error rises to 0.0439
at the deepest measured depth. A
separate head learns weights over all five depths and follows this pattern. Its largest
weights lie at middle depths, with a peak weight
$1.83\times$ uniform, while the shallow and deep endpoint weights are $0.49\times$ and
$0.76\times$ uniform. Greater transformer depth does not consistently improve action
decoding. For the tested action head, middle-depth features give lower error than the
deepest features evaluated.

\subsubsection{Target-chunk noise level}
\label{sec:idm-noise-level}

The noise sweep measures how action error changes during denoising while holding the
action head, video backbone, selected transformer depths, and backbone precision
fixed. We add flow noise using
$z_{\sigma}=(1-\sigma)z+\sigma\epsilon$. Each video segment draws a Gaussian noise sample
$\epsilon$ and reuses it at every $\sigma$. We evaluate 842 video segments from held-out
episodes: Franka (659), G1 (59), and bimanual YAM (124). For each segment, we average
unified end-effector position error over frames and end effectors, then average across
segments.

\begin{figure}[!t]
\centering
\begin{minipage}[t]{0.48\linewidth}
\centering
\includegraphics[width=\linewidth]{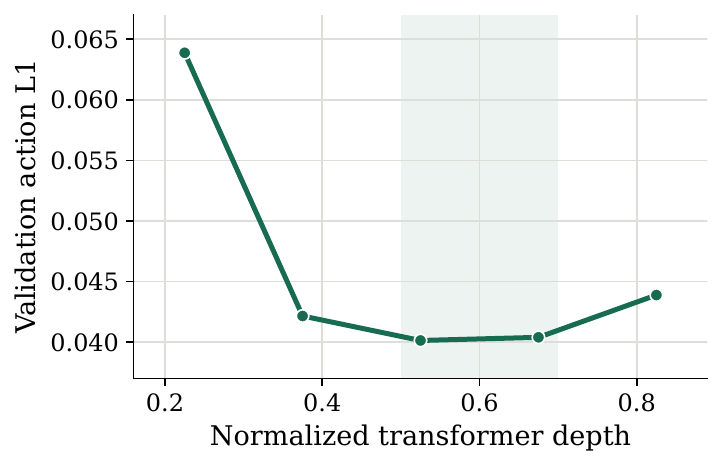}
\captionof{figure}{\captionlead{Action decoding is most accurate at middle transformer
depths.} Points show each head's best validation MAE over normalized action channels.}
\label{fig:idm-layer-sweep}
\end{minipage}
\hfill
\begin{minipage}[t]{0.48\linewidth}
\centering
\includegraphics[width=\linewidth]{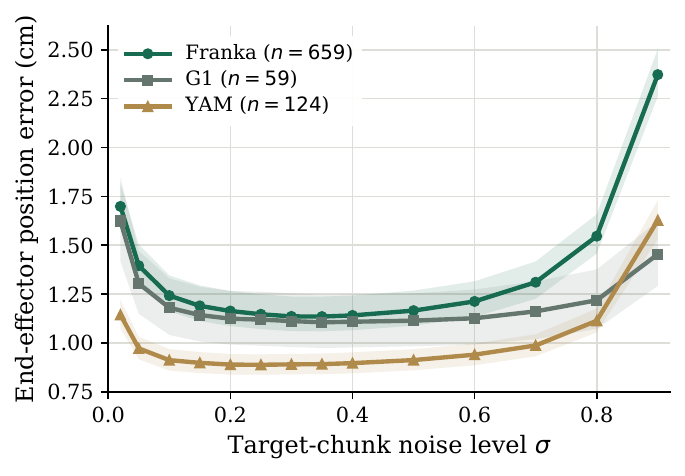}
\captionof{figure}{\captionlead{Action error is minimized at low, but non-zero noise levels.}
Curves show mean end-effector position error across
842 held-out Franka, G1, and YAM video segments.}
\label{fig:idm-future-sigma}
\end{minipage}
\end{figure}

Error remains near its minimum at the tested noise levels in $\sigma\in[0.25,0.40]$
(Figure~\ref{fig:idm-future-sigma}). For every embodiment, each point in this interval is
within 1.1\% of its minimum error. This broad minimum supports using a shared low,
non-zero noise level for action decoding across the three embodiments without
tuning each separately. The experiment measures offline action error
with a fixed head. Section~\ref{sec:zero-shot-control} evaluates closed-loop control.

\subsection{Robustness to backbone precision}
\label{sec:low-precision-action-inference}

The Mochi 2 DiT backbone dominates the computational cost of action inference.
Running the backbone partially at reduced precision can lower inference cost but also changes
the backbone features consumed by the action head. We test whether action prediction
remains accurate when the backbone runs in MXFP8
\citep{rouhani_microscaling_2023} or NVFP4 \citep{nvidia_nvfp4_2025}.

We train the cross-embodiment action head on MXFP8 backbone features. For
evaluation, we freeze the head and recompute its input features for a fixed held-out
episode set and backbone checkpoint at three precisions: bfloat16, MXFP8, and NVFP4.
End-effector translation error is the Euclidean
distance between predicted and ground-truth positions, averaged over frames, both arms
for the bimanual robots, and evaluation segments.

\begin{table}[tbp]
  \centering
  \small
  \setlength{\tabcolsep}{5pt}
  \begin{tabular}{lccccc}
    \toprule
    \multirow{2}{*}{Precision} & \multicolumn{2}{c}{Bimanual YAM} & \multicolumn{2}{c}{Franka} & Unitree G1 \\
    \cmidrule(lr){2-3}\cmidrule(lr){4-5}\cmidrule(l){6-6}
    & Joints & EE & Joints & EE & EE \\
    \midrule
    bfloat16 & $1.08 \pm 0.07$ & \textbf{0.89 $\pm$ 0.05} & \textbf{1.07 $\pm$ 0.06} & \textbf{1.14 $\pm$ 0.09} & \textbf{1.11 $\pm$ 0.14} \\
    MXFP8 & \textbf{1.07 $\pm$ 0.07} & \textbf{0.89 $\pm$ 0.05} & \textbf{1.07 $\pm$ 0.06} & \textbf{1.14 $\pm$ 0.09} & \textbf{1.11 $\pm$ 0.14} \\
    NVFP4 & $1.10 \pm 0.07$ & $0.91 \pm 0.05$ & $1.10 \pm 0.06$ & $1.18 \pm 0.09$ & $1.16 \pm 0.14$ \\
    \bottomrule
  \end{tabular}
  \caption{\captionlead{Action prediction remains accurate when the dominant backbone
  computation runs at low precision.} Gripper-tip translation error in centimeters.
  Joints and EE denote native-joint and unified
  end-effector action predictions, respectively. Values are mean $\pm$ half the 95\% bootstrap
  interval, with the best mean in each column bolded. MXFP8 matches bfloat16, while NVFP4
  adds only 0.02 to 0.05 cm.}
  \label{tab:idm-embodiment-precision}
\end{table}

MXFP8 changes mean error by less than 0.01 cm on every embodiment
(Table~\ref{tab:idm-embodiment-precision}). NVFP4 increases error by 0.02 to 0.05 cm.
The small changes show that the frozen action head tolerates reduced precision in the
backbone computation that supplies its features. This supports the use of low precision
for action inference without retraining the head for each precision.

\FloatBarrier

\section{Zero-shot control}
\label{sec:zero-shot-control}

Accurate action decoding provides the interface between video prediction and robot
execution. We evaluate the complete controller in closed loop, with fixed backbone and
action-head weights across tasks and embodiments. The five evaluation environments vary
in task, embodiment, camera placement,
physical installation, and real-to-simulation transfer. The three physical environments
are an enclosed I2RT YAM station, a freestanding YAM installation, and a Unitree G1 with
dexterous hands. The two simulated environments are MolmoSpaces in MuJoCo and bimanual
YAM tasks in SoftMimicGen.

\subsection{Evaluation protocol}
\label{sec:protocol}

For a target task, \emph{zero-shot} denotes control from a language instruction using
fixed Mochi 2 and action-head weights, with no target-task demonstration collection or
task- or embodiment-specific fine-tuning. The same weights control all evaluated tasks
and embodiments. Within each platform, the controller and robot-side actuation mapping
remain fixed across trials. Prompt construction is environment-specific. When a
vision-language model expands a raw task instruction with object and strategy details,
the evaluation retains both prompts. The Isaac Lab sweep uses hand-written templates.

We use no teleoperation recordings from the specific robot installations evaluated here.

The two physical YAM installations and the simulated SoftMimicGen YAM execute native YAM
joint-angle targets. MolmoSpaces executes native Franka joint-angle targets. For the G1,
a fixed embodiment-specific inverse-kinematics decoder converts unified end-effector and
finger predictions to arm and hand commands.

\begin{figure}[!t]
\centering
\includegraphics[width=\textwidth]{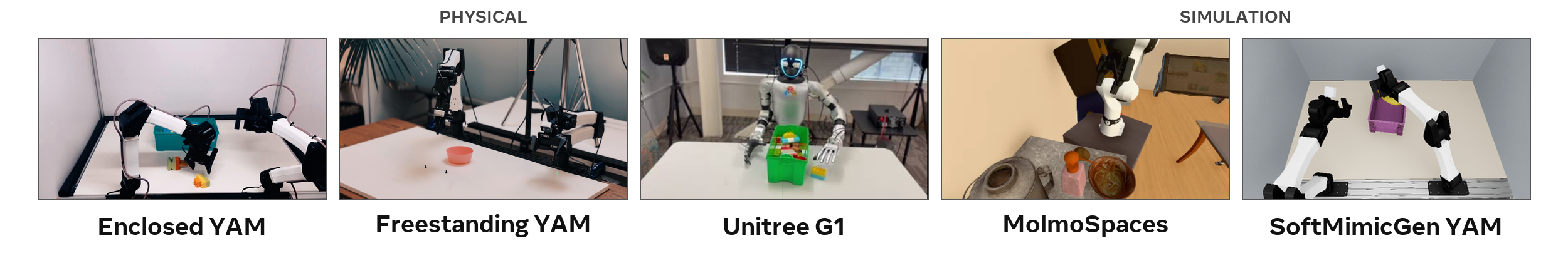}
\caption{\captionlead{Mochi 2 controls physical and simulated robots zero-shot.}
The physical evaluations use two bimanual YAM installations and
a Unitree G1 with dexterous hands. The simulated evaluations use a Franka arm in
MolmoSpaces (MuJoCo) and bimanual YAM tasks from SoftMimicGen (Isaac Lab).}
\label{fig:zero-shot-evaluation-platforms}
\end{figure}

\subsection{Simulation benchmarks}
\label{sec:simulation-control-evaluation}

Both simulation environments provide repeatable trials and programmatic success criteria.
They test closed-loop control from rendered observations under simulated dynamics.

\subsubsection{MolmoSpaces}
\label{sec:molmospaces}

MolmoSpaces-Bench provides a quantitative test of whether Mochi 2 transfers to
closed-loop manipulation in a DROID-style simulation. The benchmark uses a Franka FR3
arm with a Robotiq 2F-85 gripper in MuJoCo and evaluates picking, placement, and articulated
object manipulation under variation in scenes, object instances, rendering, and camera
placement \citep{molmospaces,khazatsky_droid_2024}. MolmoSpaces is highly correlated with
real-robot performance: its validation reports Pearson $R=0.96$ and Spearman $\rho=0.98$
between simulated and real-robot pick success \citep{molmospaces}.

We evaluate the nine manipulation suites selected by the leaderboard's All-Combined view
with receding-horizon control. At each control update, Mochi 2 predicts a video horizon,
decodes the corresponding Franka actions from backbone features, executes a prefix,
and then updates its causal history with the next rendered observation.
No released MolmoSpaces
demonstrations or benchmark evaluation episodes are used for training.

Mochi 2 reaches \molmospacesScore\% success and succeeds in 5{,}284 of the 8{,}915
episodes. It is the top end-to-end robot policy on MolmoSpaces
(Table~\ref{tab:molmospaces-leaderboard}), 10.09 percentage points ahead of the next-best
learned model, ZoeInside-VLA, and 20.59 points ahead of the next-best world action model,
Cosmos3-Nano-Policy \citep{cosmos3}.
Appendix~\ref{app:final-evaluation-tables} reports successes and trial counts for each
suite.

\begin{table}[!t]
\centering
\begin{minipage}[t]{0.535\linewidth}
\vspace{0pt}
\centering
\reporttablesetup
\begin{tabular}{@{}lcr@{}}
\toprule
Method & Type &
\shortstack[c]{Success rate\\(\%) $\uparrow$} \\
\midrule
$\pi_{0.5}$ DROID & VLA & 17.77 \\
MolmoAct2 DROID & VLA & 25.92 \\
Cosmos3-Nano-Policy & WAM & 39.00 \\
Phoenix + Gemini-ER & TAMP & 48.05 \\
ZoeInside-VLA & VLA & 49.50 \\
Cosmic + Gemini-ER & TAMP & 54.08 \\
\midrule
Mochi 2 & WAM & \textbf{\molmospacesScore} \\
\bottomrule
\end{tabular}
\captionof{table}{\captionlead{Mochi 2 is the top end-to-end robot policy on
MolmoSpaces.} TAMP denotes task-and-motion planning with foundation models. Mochi 2
is evaluated from its generalist cross-embodiment checkpoint, without DROID-specific
fine-tuning.}
\label{tab:molmospaces-leaderboard}
\end{minipage}
\hfill
\begin{minipage}[t]{0.445\linewidth}
\vspace{0pt}
\centering
\reporttablesetup
\begin{tabular}{@{}lrrrr@{}}
\toprule
\multirow{2}{*}{Object} & \multicolumn{4}{c}{Successes / trials $\uparrow$} \\
\cmidrule(lr){2-5}
& Bin & Bowl & Container & Total \\
\midrule
Banana & 5/5 & 5/5 & 5/5 & 15/15 \\
Foam brick & 5/5 & 5/5 & 5/5 & 15/15 \\
Mustard bottle & 3/5 & 3/5 & 4/5 & 10/15 \\
Soup can & 4/5 & 5/5 & 5/5 & 14/15 \\
Dex cube & 5/5 & 5/5 & 5/5 & 15/15 \\
\midrule
Total & 22/25 & 23/25 & 24/25 & 69/75 \\
\bottomrule
\end{tabular}
\captionof{table}{\captionlead{Mochi 2 succeeds in 69 of 75 SoftMimicGen YAM trials.}
Each entry reports successes after release and settling in five trials per condition.}
\label{tab:isaac-lab-yam-results}
\end{minipage}
\end{table}

Mochi 2 supports fine-grained captions that allow an operator to specify the robot's
execution strategy in detail. Before each MolmoSpaces rollout, we use Gemini 3.7 Flash to expand
the benchmark instruction using the initial observation and task metadata, following the
prompt-upsampling approach introduced for DALL-E~3 \citep{dalle3}. The expanded prompt
specifies the current task stage, ordered motion plan, object and placement details,
approach direction, contact part, finger alignment, and a grasp or pushing strategy. We
hold the prompt fixed throughout the episode and provide no rollout feedback.
We use this verbose template for uniformity across MolmoSpaces, not as a requirement
for zero-shot control. In real-robot control and our other zero-shot control experiments,
prompts are generally simpler, consisting mainly of the task, current stage, and strategy
rather than fine-grained step-by-step instructions.

\begin{figure}[!t]
\centering
\begin{minipage}[t]{0.31\linewidth}
\vspace{0pt}
\raggedright
\includegraphics[width=\linewidth]{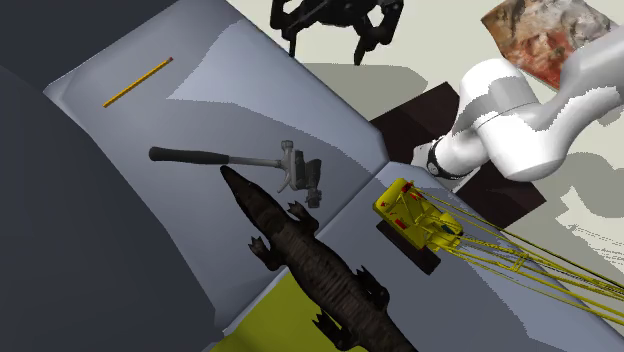}

\vspace{0.35em}
{\sffamily\bfseries Benchmark instruction}\par
\scriptsize\ttfamily
Pick up the tool.
\end{minipage}
\hfill
\begin{minipage}[t]{0.65\linewidth}
\vspace{0pt}
\raggedright
{\sffamily\bfseries Upsampled prompt}\par
\begin{tcolorbox}[
  colback=black!4,
  colframe=black!4,
  boxrule=0pt,
  arc=1mm,
  boxsep=0pt,
  left=0.7em,
  right=0.7em,
  top=0.6em,
  bottom=0.6em,
  before skip=0.35em,
  after skip=0pt
]
\scriptsize\ttfamily\raggedright
{\sffamily\bfseries Next steps:} First, move the gripper down toward the hammer. Then,
grasp the handle securely. Finally, lift the hammer up into the air.\par\smallskip
{\sffamily\bfseries Current stage:} Pick up the hammer.\par\smallskip
{\sffamily\bfseries Strategy:} Descend toward the hammer from above, orienting the open
gripper jaws perpendicular across the handle shaft. Close the fingers securely around the
middle of the handle before lifting it up.\par\smallskip
{\sffamily\bfseries Overall task:} Pick up the hammer and lift it clear of the sofa cushion.\par\smallskip
{\sffamily\bfseries Objects:} The hammer is on the sofa cushion near the toy alligator,
with a yellow pencil and a yellow toy crane nearby.
\end{tcolorbox}
\end{minipage}

\vspace{0.8em}

\begin{minipage}[t]{0.31\linewidth}
\vspace{0pt}
\raggedright
\includegraphics[width=\linewidth]{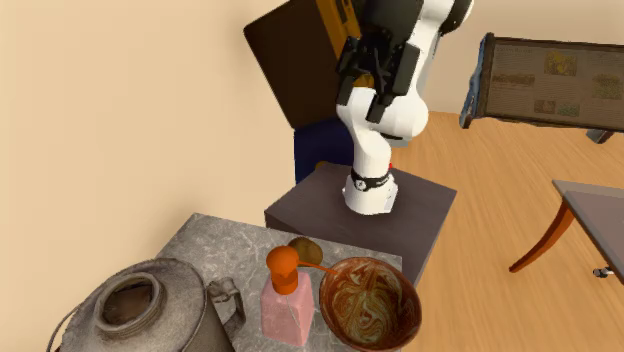}

\vspace{0.35em}
{\sffamily\bfseries Benchmark instruction}\par
\scriptsize\ttfamily
Pick up the foodstuff and place it in or on the glossy brown ceramic bowl with swirls.
\end{minipage}
\hfill
\begin{minipage}[t]{0.65\linewidth}
\vspace{0pt}
\raggedright
{\sffamily\bfseries Upsampled prompt}\par
\begin{tcolorbox}[
  colback=black!4,
  colframe=black!4,
  boxrule=0pt,
  arc=1mm,
  boxsep=0pt,
  left=0.7em,
  right=0.7em,
  top=0.6em,
  bottom=0.6em,
  before skip=0.35em,
  after skip=0pt
]
\scriptsize\ttfamily\raggedright
{\sffamily\bfseries Next steps:} First, move the gripper toward the potato resting on the
table. Then, grasp the potato and lift it up. Next, transport it over the glossy brown
ceramic bowl with swirls. Finally, lower the potato inside the bowl, release the grasp, and
retreat upward.\par\smallskip
{\sffamily\bfseries Current stage:} Place the potato inside the glossy brown ceramic bowl.\par\smallskip
{\sffamily\bfseries Strategy:} Approach the potato from above, aligning the open gripper
fingers across its central width, then close firmly against opposite sides of its outer
surface.\par\smallskip
{\sffamily\bfseries Overall task:} Pick up the potato and place it inside the glossy brown
ceramic bowl with swirls.\par\smallskip
{\sffamily\bfseries Objects:} The potato rests on the counter near the pink dispenser with
an orange pump, the glossy brown ceramic bowl with swirls, and a metal watering can.
\end{tcolorbox}
\end{minipage}
\caption{\captionlead{Prompt upsampling converts a short task instruction into a structured
control prompt.} In both examples, Mochi 2 fails with the benchmark instruction and succeeds
with the image-grounded upsampled prompt. The expansion
identifies the target object, resolves the requested spatial relation, and specifies the
grasp and motion sequence. This verbose template standardizes prompting across MolmoSpaces;
our other zero-shot control experiments generally use simpler task, stage, and strategy prompts.}
\label{fig:molmospaces-prompt-upsampling}
\end{figure}

The structured prompting recipe improves closed-loop execution. With controller weights
fixed, Mochi 2 reaches 45.84\% All-Combined success with the original benchmark instructions
and 59.59\% with image-grounded structured prompts, a gain of 13.75 percentage points on the
same 8{,}915 benchmark episodes. On the 8{,}475 episodes outside the 440-episode subset
used to develop the prompting recipe, the gain is 13.78 points. The recipe combines
image-grounded task expansion with standardized caption fields to specify the intended
behavior and its context.

\subsubsection{SoftMimicGen YAM in Isaac Lab}
\label{sec:isaac-lab-yam}

SoftMimicGen provides robot-manipulation environments in Isaac
Lab~\citep{moghani_softmimicgen_2026,mittal_isaaclab_2025}. We use its YAM environments
to test whether Mochi 2 can perform zero-shot, closed-loop bimanual pick-and-place as the
object and destination vary. The evaluation uses one overhead and two wrist cameras. At
every control update, Mochi 2 generates a one-second video horizon, and the YAM action
head decodes a 14-dimensional trajectory with six joint targets and one gripper command
per arm. We resample the trajectory from 24 to 30\,Hz, execute it, and update the causal
history with the next rendered observation.

We evaluate 15 object--destination conditions with five trials per condition. A fixed
structured caption names the robot, workspace, camera layout, object, destination,
overall task, and ordered manipulation strategy. The controller uses this caption
throughout a rollout of at most 40 model calls.

Mochi 2 succeeds in 69 of 75 trials after commanded release and settling, for a 92.0\%
success rate (Table~\ref{tab:isaac-lab-yam-results}). Every object--destination condition
succeeds in at least three of five trials.
Figure~\ref{fig:zero-shot-evaluation-platforms} shows the terminal observation from a
successful banana-to-bin rollout.

\subsection{Zero-shot control of real robots}
\label{sec:hardware-results}

The physical evaluations test zero-shot control of bimanual YAM and a Unitree G1 on tasks
requiring distinct objects, contacts, and motion strategies.
For each task, the operator supplies a stage prompt but provides no
teleoperation, waypoints, or action corrections during execution. Each task receives at
most two attempts. Mochi 2 succeeds on all 56 bimanual YAM tasks and 21 Unitree G1 tasks
within this budget, spanning two YAM installations and a dexterous humanoid on tasks
ranging from precision placement to dynamic manipulation.
Figures~\ref{fig:zero-shot-skills}
and~\ref{fig:zero-shot-humanoid} summarize the successful executions.

\subsubsection{Bimanual YAM}
\label{sec:bimanual-yam}

We evaluate two bimanual YAM installations. The enclosed lightbox installation is an I2RT YAM
Standardized Teleoperation Station \citep{i2rt_yam_station}, configured with two follower
arms, crankshaft grippers, and fixed lighting. The freestanding installation uses
linear rail grippers in an open office-kitchen workspace and is evaluated from two
camera placements. Both installations use three RealSense D405 cameras for monocular
RGB capture. Each visual observation combines a head view with left and right wrist views.

The action head produces a 14-dimensional trajectory containing six joint-angle targets
and one gripper command for each arm. Both installations play model waypoints at 24~Hz,
interpolate them at 100~Hz, and use the pipelined control schedule described in
Section~\ref{sec:real-observation-grounded-control}.

The uncut executions in Figure~\ref{fig:zero-shot-skills} last 12 to 99 seconds.
The tasks require precision placement
and insertion, sorting and multi-object packing, articulated-object interaction, pouring,
contact-rich tool use, deformable manipulation, and long-horizon cleanup. Examples include
placing screws into a bowl, sorting plates by color, opening an air fryer, pouring into
containers, folding a towel, and packing groceries. Figure~\ref{fig:zero-shot-skills}
shows three frames from 33 of the 56 successful tasks. Appendix~\ref{app:yam-executions} shows
seven frames from each of 56 rollouts spanning task and object conditions,
including handoffs, commanded grasp strategies, and placement of diverse objects.

\subsubsection{Unitree G1 with dexterous hands}

The third physical platform is a Unitree G1 \citep{unitree_g1} with two BrainCo Revo~2
hands \citep{brainco_revo2}. Each arm contributes seven controlled joints. Each hand has
six active joints and eleven total kinematic degrees of freedom, represented to the
controller by six normalized closure coordinates. We lock the remaining body joints in a
seated or standing configuration and use a passive safety harness.
The visual input combines a head-mounted camera view with left and right wrist-camera views.

The generalist action head predicts unified end-effector and finger targets.
The G1 action decoder applies embodiment-specific inverse kinematics to produce a
26-dimensional trajectory containing 14 arm-joint targets and 12 hand coordinates. The
robot controller checks inverse-kinematics convergence, joint limits, speed, and
self-collision before executing the accepted trajectory. The G1 controller uses
synchronous control, playing decoded waypoints at 11~Hz with interpolation at 110~Hz and arm
commands republished at 250~Hz.

The 21 tasks require left- and right-handed control, single-arm and bimanual manipulation,
multi-object packing, articulated-object interaction, dexterous placement, and dynamic
motion. Examples include egg and Lego packing, air-fryer and printer-door opening,
tissue pulling, bowl stacking, ball tossing, and die rolling.
Figure~\ref{fig:zero-shot-humanoid} shows three frames from 20 tasks.
Appendix~\ref{app:humanoid-filmstrips} shows seven per execution for all 21 tasks.

\FloatBarrier

\section{Value prediction from causal video features}
\label{sec:decoding-reward-from-predicted-futures}
\FloatBarrier

We test whether the representations learned through causal video prediction encode
\textbf{task progress, completion, and relative execution quality}. We probe frozen Mochi~2
features with a lightweight value head, training only the head to extract this information.
Here \emph{task value} denotes these
instruction-conditioned estimates for a trajectory segment, rather than a Bellman-trained
critic.

\paragraph{Value head.}
\label{sec:a-value-head-on-frozen-features}

The value head reads frozen backbone features.
Conditioned on the caption, the head produces a ten-bin distribution over normalized
within-instruction progress, a per-frame completion probability, and a Bradley--Terry
preference score. We train only the value-head parameters. The caption is necessary because
value is task dependent: the same physical state can be progress for one instruction and a
failure for another.

The preference output trains on three pair types: a segment with its correct or an
incorrect task caption, a segment played forward or backward, and successful or failed
attempts. These pairs test instruction grounding, temporal direction, and execution quality,
respectively.

\FloatBarrier
\paragraph{Evaluation.}
\label{sec:what-the-frozen-features-already-carry}

We evaluate on 701 held-out, instruction-conditioned windows from 102 episodes collected on
one bimanual YAM rig. We remove prompt attributes that directly reveal success or failure and
assign each complete rollout to either training or evaluation.
Table~\ref{tab:value-head-capabilities} reports the five evaluation metrics. Value order
correlation (VOC) measures agreement with within-instruction ground-truth progress.
Table~\ref{tab:value-head-benchmark} compares the Mochi~2 value head with RoboMeter-4B
\citep{liang2026robometer} on the same held-out windows, using the same metric implementation
for every row. We report local progress VOC and failure AUROC.

\begin{table}[H]
\centering
\begin{minipage}[t]{0.46\linewidth}
\vspace{0pt}
\centering\reportcompacttablesetup
\begin{tabularx}{\linewidth}{@{}YYr@{}}
\toprule
Evaluation & Metric & Score $\uparrow$ \\
\midrule
Instruction grounding & Pairwise accuracy & 0.995 \\
Temporal direction & Pairwise accuracy & 0.991 \\
Task progress & VOC & 0.984 \\
Execution quality & Pairwise accuracy & 0.690 \\
Failure detection & AUROC & 0.718 \\
\bottomrule
\end{tabularx}
\caption{\captionlead{Frozen Mochi 2 features support instruction-conditioned progress and
outcome estimation.}}
\label{tab:value-head-capabilities}
\end{minipage}\hfill
\begin{minipage}[t]{0.50\linewidth}
\vspace{0pt}
\centering\reportcompacttablesetup
\begin{tabularx}{\linewidth}{@{}Yrr@{}}
\toprule
Model and adaptation & \shortstack{Progress\\VOC\\$\uparrow$} & \shortstack{Failure\\AUROC\\$\uparrow$} \\
\midrule
RoboMeter-4B, zero-shot & 0.565 & 0.582 \\
RoboMeter-4B, task-level LoRA & 0.833 & 0.659 \\
Mochi~2 value head, frozen backbone & \textbf{0.984} & \textbf{0.718} \\
\bottomrule
\end{tabularx}
\caption{\captionlead{Mochi~2 features support task-conditioned value estimation for both
progress and failure.}}
\label{tab:value-head-benchmark}
\end{minipage}
\end{table}

Together, these probing results show that Mochi 2's frozen causal video representations
contain information about task progress, completion, and execution quality that a
lightweight head can extract. The head is sensitive to instruction
identity and temporal direction, tracks within-instruction progress, and distinguishes
successful from failed attempts. It exceeds both zero-shot and LoRA-adapted RoboMeter on
progress correlation and failure detection in this held-out set. Thus, the same frozen
representation supports both decoding robot commands
(Section~\ref{sec:decoding-actions-from-predicted-futures}) and evaluating task progress
relative to the prompt.

\section{Related work}
\label{sec:related-work}

World models have long promised to support control by predicting how the environment will
respond to candidate actions. Early methods learned compact dynamics for planning
\citep{sutton_dyna_1991,ha_worldmodels_2018,hafner_planet_2019,hafner_dreamer_2020}, while
action-conditioned video models extended this approach to raw pixels in games and
robotic interaction \citep{oh_actionconditional_2015,finn_videoprediction_2016}. SV2P
and SAVP represented multiple plausible continuations rather than averaging incompatible
outcomes \citep{babaeizadeh_sv2p_2017,lee_savp_2018}. Visual-foresight controllers used
these predictions to optimize actions and replan from new camera observations on real
robots \citep{finn_visualforesight_2017,ebert_visualforesight_2018,ebert_retrying_2018}.

Imagination training optimizes a policy on trajectories generated by a learned dynamics
model. Dyna introduced policy updates from model-generated experience, MBPO trains
policies on short synthetic rollouts branched from real data, and Dreamer optimizes
policies through latent rollouts
\citep{sutton_dyna_1991,janner_mbpo_2019,hafner_dreamer_2020}. Dreamer 4 scales this
recipe to a transformer world model trained primarily from unlabeled video, while
DayDreamer applies imagination learning to physical robots
\citep{hafner_dreamer4_2025,wu_daydreamer_2022}. UniSim trains policies inside a
generative video simulator \citep{yang_unisim_2023}. Mochi 2 uses its cross-embodiment
causal video model as a simulator and demonstrates policy improvement from self-forced
robot rollouts.

Scaling video world models introduces a choice between generating visual
observations and predicting in representation space. Generative systems such as GAIA-1,
UniSim, iVideoGPT, and Cosmos use action and language conditioning for controllable
simulation, planning, or model-based reinforcement learning
\citep{hu_gaia1_2023,yang_unisim_2023,wu_ivideogpt_2024,cosmos}. V-JEPA 2 instead
pretrains a predictive video encoder without action supervision, then post-trains an
action-conditioned latent model for image-goal planning on real robots \citep{vjepa2}.
Mochi 2 scales generative video prediction to causal, synchronized multi-view
prediction and uses its backbone for simulation and control.

Recent methods jointly align and distill diffusion models using reward objectives
\citep{rewarded_dmd,dmdr}. D-OPSD uses privileged target-image context to continually tune
an existing few-step image generator through on-policy velocity matching \citep{dopsd}.
Our DMSD algorithm (Section~\ref{sec:distribution-matching-distillation}) instead aligns a
student with a privileged-conditioned teacher through reverse-KL distribution matching.

For robot control, action-free video must ultimately connect observed behavior to
executable commands. Pseudo-action methods convert video into training labels by
extracting hand poses, quantizing latent actions, or training an inverse dynamics model
on a labeled subset \citep{schmidt_lapo_2024,ye_lapa_2025,kareer_egomimic_2024}.
Representation methods such as R3M and VIP instead learn features or rewards before
fitting a policy on robot data \citep{nair_r3m_2023,ma_vip_2023}. Video-generative
approaches make the connection at inference: UniPi extracts actions from a
text-conditioned video plan, VLP searches over generated video, AVDC recovers actions
through dense correspondence, and Gen2Act conditions a robot policy on generated human
motion \citep{unipi,du_vlp_2023,ko_avdc_2023,bharadhwaj_gen2act_2024}. DreamGen labels
generated robot videos with latent actions or inverse dynamics and uses those trajectories
to train a separate policy \citep{jang_dreamgen_2025}. Mochi 2 keeps the generative
backbone in the control loop and decodes commands directly from features computed during
video generation.

GEN-0 reports that increasing physical-interaction pretraining reduces next-action error
across 16 downstream task sets and improves real-robot success in blind A/B evaluations
\citep{generalist2025gen0}.

World-action models bring prediction and control into the same architecture, but differ
in which modalities they generate and how action prediction uses video. Unified World
Models and WorldVLA jointly model actions and future images
\citep{uwm,cen_worldvla_2025}. Genie Envisioner combines an instruction-conditioned video
model with an action decoder and a separate action-conditioned simulator
\citep{liao_genieenvisioner_2025}. Dyna-2 co-trains future-video and reactive-action
prediction, while LingBot-VA 2.0 updates an asynchronous video-action
policy with real observations \citep{dyna2,lingbotva2}. Mochi 2 generates video as its
primary output, conditions that generation on actions for simulation, and decodes robot
commands from backbone features during generation. This factorization supports
action-free video pretraining, synchronized multi-camera rollouts, self-forced
simulation, and synchronous, receding-horizon, and pipelined control.

Video generation can also guide control without directly producing robot commands.
VIPER uses likelihoods from a pretrained video prediction model as rewards for
reinforcement learning, learning behaviors from action-free expert videos
\citep{viper}.
$\pi_{0.7}$ conditions a policy on a generated subgoal image, and SuSIE produces edited
goal frames
\citep{pi07,susie}. WorldGym evaluates robot policies through action-conditioned video
rollouts \citep{quevedo_worldgym_2025}. Mochi 2 uses self-forced rollouts for policy
evaluation and improvement while retaining its causal video backbone for real-time
action generation.

\section{Conclusion}
\label{sec:conclusion}

Mochi 2 brings physical prediction, robot control, and task evaluation together through
a shared causal video representation. We scale our approach across physical-interaction
data, model capacity, and training compute to improve physical prediction and robot
control. Our evaluations demonstrate complementary benefits of this scaling: more
physically faithful generation and more accurate, data-efficient action decoding.
We use language instructions to specify tasks for Mochi 2 across physical and simulated
robots, keeping the backbone and action-head weights fixed. Action-conditioned simulation
further provides successful and unsuccessful experience for policy improvement, while a
lightweight value head estimates task progress and outcomes from frozen prediction
features. Together, these results outline a route to generalist robotics in which broadly
learned physical knowledge supports new tasks without a separate demonstration-collection
and fine-tuning cycle for each one.

\section*{Contributors}
\label{sec:contributors}

\textbf{Project Leads:} Ajay Jain, Paras Jain\\
\textbf{Core Contributors:} Nader Asadi, Sidd Rao, Samarth Saran\\
\textbf{Supporting Contributors:} Yue Fan, Shyamgopal Karthik, Nick Liu, Andrew Xue\\[5pt]
Work done while at Genmo.

\begingroup
\setlength{\bibsep}{2pt plus 0.3pt}

\endgroup

\clearpage
\beginappendix

\section{Action representation and conditioning details}
\label{app:action-representation}

The unified action vector uses a canonical layout of 34 channels, with 17 for each arm
(Table~\ref{tab:action-specification}).

\begin{table}[H]
\centering
\reporttablesetup
\begin{tabular}{@{}lllr@{}}
\toprule
Indices & Arm & Component & Channels \\
\midrule
0--2 & Left & End-effector position & 3 \\
3--8 & Left & End-effector rotation & 6 \\
9 & Left & Parallel-gripper aperture & 1 \\
10--16 & Left & Canonical finger controls & 7 \\
\midrule
17--19 & Right & End-effector position & 3 \\
20--25 & Right & End-effector rotation & 6 \\
26 & Right & Parallel-gripper aperture & 1 \\
27--33 & Right & Canonical finger controls & 7 \\
\bottomrule
\end{tabular}

\caption{\captionlead{A fixed channel layout and presence mask represent supported
embodiments.} The full 34-channel vector uses zero-based indices: 0--16 for the left
arm and 17--33 for the right arm. Each arm has position, continuous 6D rotation,
parallel-gripper aperture, and canonical finger-control slots. A presence mask
marks unavailable arms or controls as absent; parallel-gripper and dexterous-finger
channels are mutually exclusive for each end effector.}
\label{tab:action-specification}
\end{table}

We evaluate dexterous-hand simulation using the unified action space on several simulated hardware configurations, including BrainCo, Inspire, Sharpa Wave, and Unitree G1 Dex3.

End-effector positions use meters and rotations use a continuous 6D representation
\citep{zhou_rotation_2019}. Per-embodiment linear maps assign native hand joints to canonical finger
channels. Gripper and finger controls are normalized using pinned open and closed
anchors from device travel or vendor joint limits, with $+1$ denoting open.

\section{WorldJudge evaluation protocol}
\label{app:human-study-rubric-instruction-list-and-design}

\paragraph{Evaluation set.}
WorldJudge contains 20 evaluation examples. Each example provides multi-view initial
observations, a manipulation instruction, and a real reference clip of the robot
embodiment. The tasks cover pick-and-place, sorting and organization, precision insertion,
articulated objects, deformable objects, and other dexterous manipulation across bimanual
and humanoid robots.
Figure~\ref{fig:worldjudge-examples} illustrates a subset of ten examples from this evaluation set.

We evaluate Mochi 2, Seedance 2.0, MiniMax H3, Cosmos 3, Gemini Omni, Veo 3.1 Fast,
Runway Gen-4.5, Wan 2.2, and LTX 2.3
\citep{seedance2,minimaxh3,cosmos3,geminiomni,veo31,runwaygen45,wan22,ltx23}.
Every model receives the same initial
observations and instruction for an example. The generation set contains six- and
eight-second Mochi 2 variants. The primary fit assigns both variants to the same model
identity and excludes their direct comparisons.

We ran the benchmark with an expanded pool of models. One further model, which ranked in
the lower half of that pool, restricts publication of benchmark results and is excluded
from the results we report. Counting that model, the base comparison round contains 880
pairwise comparisons. We subsequently evaluate MiniMax H3 against both Mochi 2 variants
and the eight other external models in the pool on the same 20 examples under the same
annotation protocol. These 200 additional comparisons produce a complete comparison graph
with 1{,}080 comparisons in total. The ratings are fit to all 1{,}080 comparisons.

\paragraph{Rating rubric.}
Raters judge ten criteria organized into five categories. The reference clip grounds the
embodiment criteria in the appearance of the physical robot rather than the rater's
memory. Raters select the first video, the second video, or a tie for each criterion.

\begin{table}[htbp]
\centering
\reporttablesetup
\begin{tabular}{@{}>{\raggedright\arraybackslash}p{0.20\linewidth}p{0.23\linewidth}p{0.50\linewidth}@{}}
\toprule
Category & Criterion & Definition \\
\midrule
Physics: Embodiment & Robot-body fidelity & Robot morphology, links, structure, and cabling match the reference embodiment. \\
& End-effector fidelity & The gripper or hand retains the correct category, geometry, and articulation. \\
& Camera stability & The generation preserves the supplied viewpoints without spurious drift or camera motion. \\
\midrule
Physics: Interaction & Object persistence & Objects retain their identity, count, color, and location without unexplained changes. \\
& Contact mechanics & Grasping and object motion follow plausible contact without interpenetration. \\
& Shape preservation & Rigid objects do not bend, stretch, melt, or otherwise deform unrealistically. \\
& Motion realism & Objects and robots move without floating, shaking, phantom motion, or discontinuous speed. \\
\midrule
Multi-View Consistency & Multi-view consistency & Simultaneous views agree in timing, robot pose, objects, and scene state. \\
\midrule
Prompt Adherence & Instruction adherence & Completion of the requested action with the correct object and manner. \\
\midrule
Aesthetics & Visual quality & Sharpness, texture stability, temporal consistency, and absence of visible artifacts. \\
\bottomrule
\end{tabular}
\caption{\captionlead{WorldJudge measures Physics: Embodiment, Physics: Interaction,
Multi-View Consistency, Prompt Adherence, and Aesthetics.} Raters apply all ten criteria
to every pairwise comparison.}
\label{tab:worldjudge-rubric}
\end{table}

\paragraph{Blinding and adjudication.}
Every video receives an opaque identifier before annotation. The rater interface contains
only the two generated videos, the instruction, and the reference embodiment clip. It
contains no model name, checkpoint label, generation date, or source path. We verify the
resolution, aspect ratio, and multi-view composition of every pair before annotation so
that presentation format does not reveal model identity. Presentation side and comparison
order are randomized.

Trained annotators rate every comparison from a written rubric. An
independent review pass adjudicates the final labels. The completed study contains one
final label for every comparison and criterion, yielding 10{,}800 criterion-level judgments.

\paragraph{Rating model and uncertainty.}
We encode a preference for the first video as one, a tie as one half, and a preference for
the second video as zero. For comparison $k$, the composite outcome $S_k$ is the mean of
its ten criterion labels. We fit one Bradley--Terry model \citep{bradleyterry} to the 1{,}080
composite outcomes. For models $i$ and $j$,

\begin{equation}
  \label{eq:bradley-terry-rating}
  \Pr(i \succ j)
  =\frac{\exp(\beta_i)}{\exp(\beta_i)+\exp(\beta_j)},
  \qquad
  R_i=1000+\frac{400}{\log 10}\beta_i.
\end{equation}

We center strengths before converting to Elo. Fitted preference probabilities depend
only on rating differences. We compute 95\% intervals by nonparametrically bootstrapping
the 1{,}080 pairwise comparisons.

\begin{table}[H]
\centering
\reporttablesetup
\begin{tabular}{@{}rlrr@{}}
\toprule
Rank & Model & Elo $\uparrow$ & 95\% interval \\
\midrule
1 & \textbf{Mochi 2} & \textbf{1154.2} & \textbf{[1145.0, 1163.1]} \\
2 & Seedance 2.0 & 1071.5 & [1061.4, 1081.7] \\
3 & MiniMax H3 & 1024.5 & [1012.2, 1037.3] \\
4 & Cosmos 3 & 1007.1 & [996.1, 1017.7] \\
5 & Gemini Omni & 992.3 & [981.1, 1003.8] \\
6 & Veo 3.1 Fast & 955.4 & [944.1, 966.9] \\
7 & Wan 2.2 & 950.0 & [939.1, 960.5] \\
8 & Runway Gen-4.5 & 947.6 & [937.6, 956.7] \\
9 & LTX 2.3 & 917.7 & [907.6, 927.5] \\
\bottomrule
\end{tabular}
\caption{\captionlead{Mochi 2 leads WorldJudge by 82.7 Elo points.} Intervals bootstrap
the 1{,}080 pairwise comparisons.}
\label{tab:worldjudge-leaderboard}
\end{table}

\paragraph{Model-scale comparison.}
We expand WorldJudge with 120 held-out episodes from 12 embodiments and step-by-step
prompts. We compare the 1.4B dense model and the 45B sparse model on these episodes and
the original 20 WorldJudge examples. Every paired comparison uses the same initial frame,
prompt, video geometry, duration, frame rate, and noise seed. Trained raters apply the same
ten WorldJudge criteria with model identity hidden and presentation side balanced.
Table~\ref{tab:worldjudge-scaling}
reports the complete criterion-level results.

\begin{table}[H]
\centering
\reporttablesetup
\begin{tabular}{@{}lrrrr@{}}
\toprule
Criterion & 45B wins & Ties & 1.4B wins & 45B score (\%) $\uparrow$ \\
\midrule
\multicolumn{5}{@{}l}{\textbf{Physics: Embodiment}} \\
Robot-body fidelity & 53 & 74 & 13 & 64.29 \\
End-effector fidelity & 53 & 82 & 5 & 67.14 \\
Camera stability & 22 & 115 & 3 & 56.79 \\
\midrule
\multicolumn{5}{@{}l}{\textbf{Physics: Interaction}} \\
Object persistence & 80 & 49 & 11 & 74.64 \\
Contact mechanics & 82 & 44 & 14 & 74.29 \\
Shape preservation & 88 & 44 & 8 & 78.57 \\
Motion realism & 48 & 63 & 29 & 56.79 \\
\midrule
\multicolumn{5}{@{}l}{\textbf{Multi-View Consistency}} \\
Multi-view consistency & 36 & 96 & 8 & 60.00 \\
\midrule
\multicolumn{5}{@{}l}{\textbf{Prompt Adherence}} \\
Instruction adherence & 42 & 90 & 8 & 62.14 \\
\midrule
\multicolumn{5}{@{}l}{\textbf{Aesthetics}} \\
Visual quality & 71 & 56 & 13 & 70.71 \\
\midrule
\textbf{All criteria} & \textbf{575} & \textbf{713} & \textbf{112} & \textbf{66.54} \\
\bottomrule
\end{tabular}
\caption{\captionlead{The 45B model leads across all ten WorldJudge criteria.} Scores
credit ties as one half. Each criterion contains 140 paired comparisons.}
\label{tab:worldjudge-scaling}
\end{table}

\clearpage
\begingroup
\newcommand{\worldjudgeexample}[3]{%
  \begin{minipage}[t]{0.19\textwidth}
    \vspace{0pt}
    \centering
    \includegraphics[width=\linewidth,height=1.05in,keepaspectratio]{#2}\par
    \vspace{1pt}
    {\scriptsize\raggedright\textbf{#1.} #3\par}
  \end{minipage}%
}
\begin{figure}[H]
\centering
\setlength{\tabcolsep}{2.5pt}
\renewcommand{\arraystretch}{1.0}
\begin{tabular}{@{}ccccc@{}}
\worldjudgeexample{1}{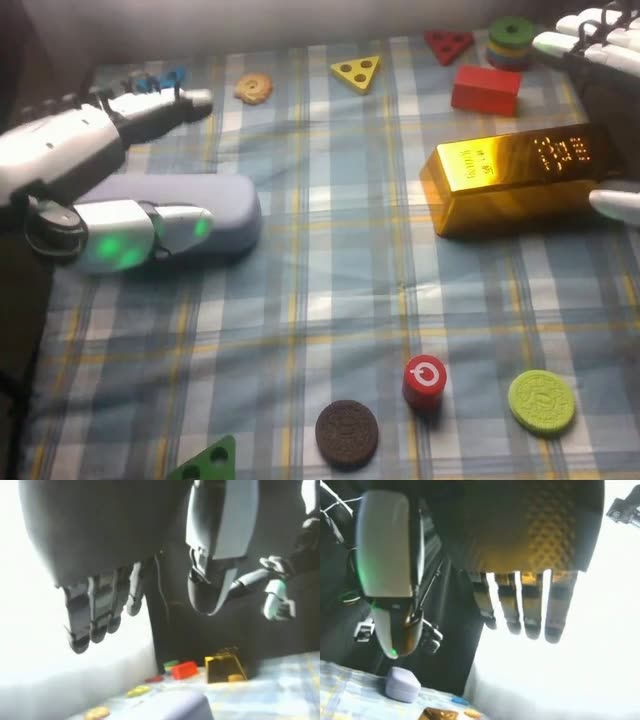}{Place the glasses case in the middle of the table with the left gripper.} &
\worldjudgeexample{2}{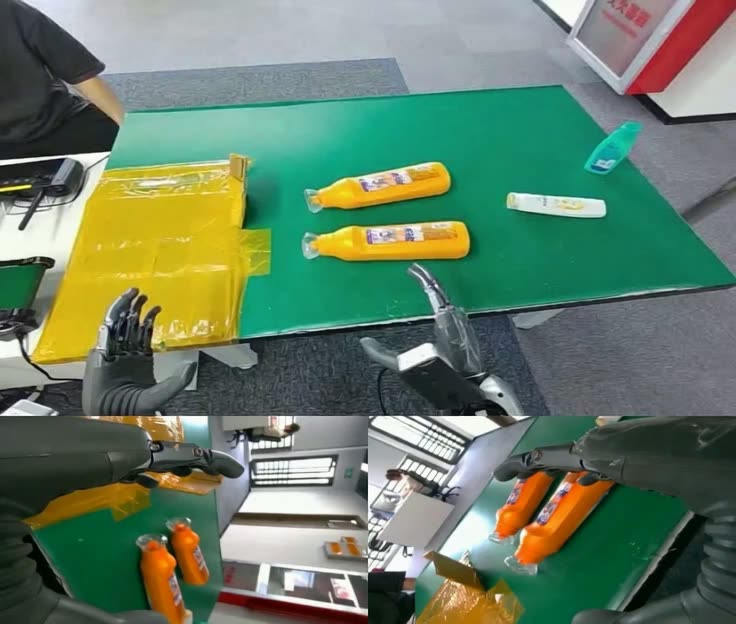}{Pick up the bottle from the table.} &
\worldjudgeexample{3}{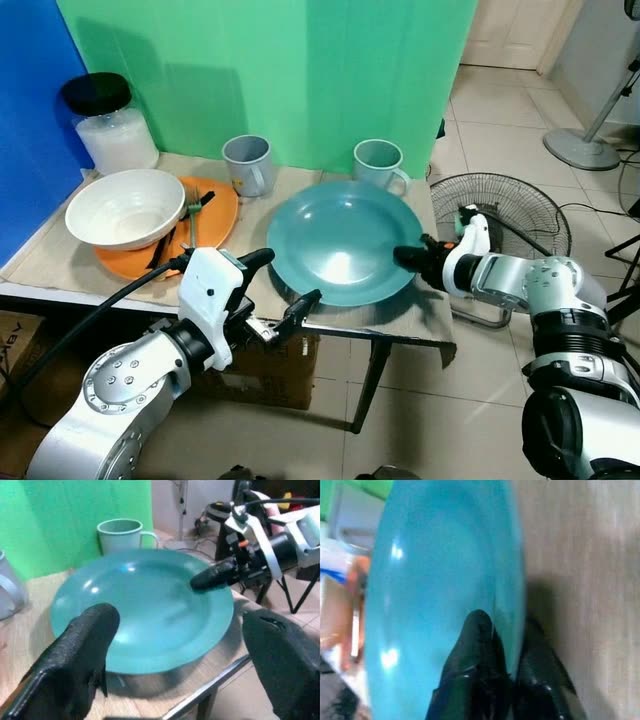}{Move to the table.} &
\worldjudgeexample{4}{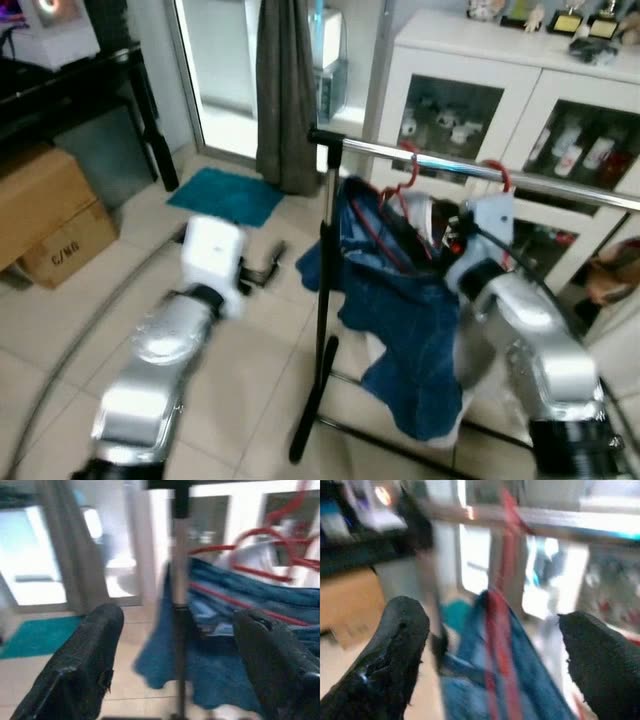}{Pick clothes from the clothing rack.} &
\worldjudgeexample{5}{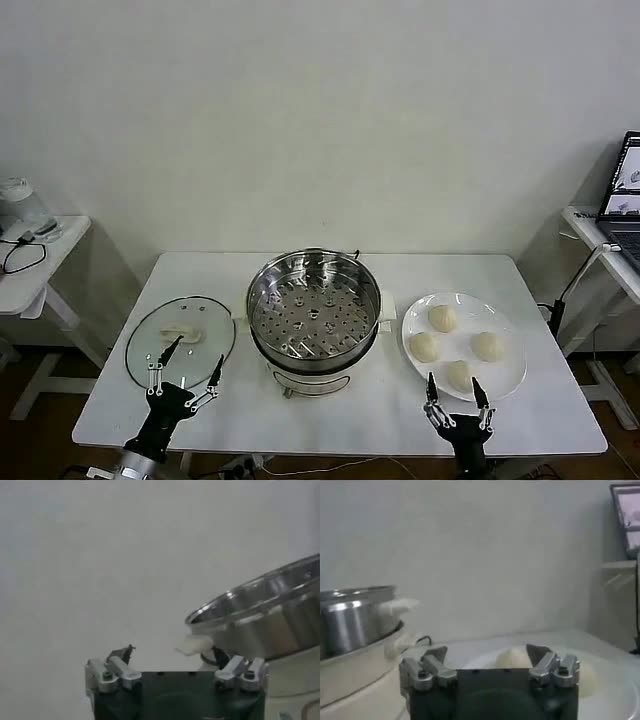}{Grasp the baozi on the plate with the right gripper.} \\[8pt]
\worldjudgeexample{6}{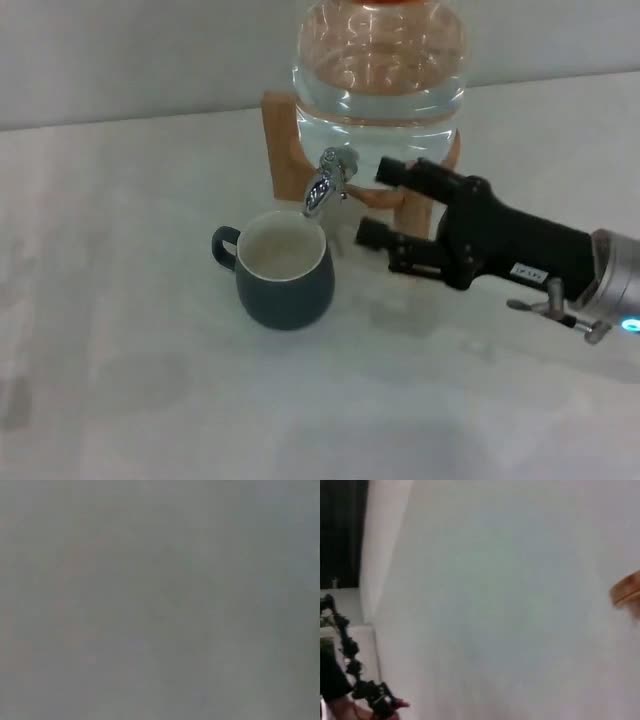}{Close the dispenser valve with the right gripper.} &
\worldjudgeexample{7}{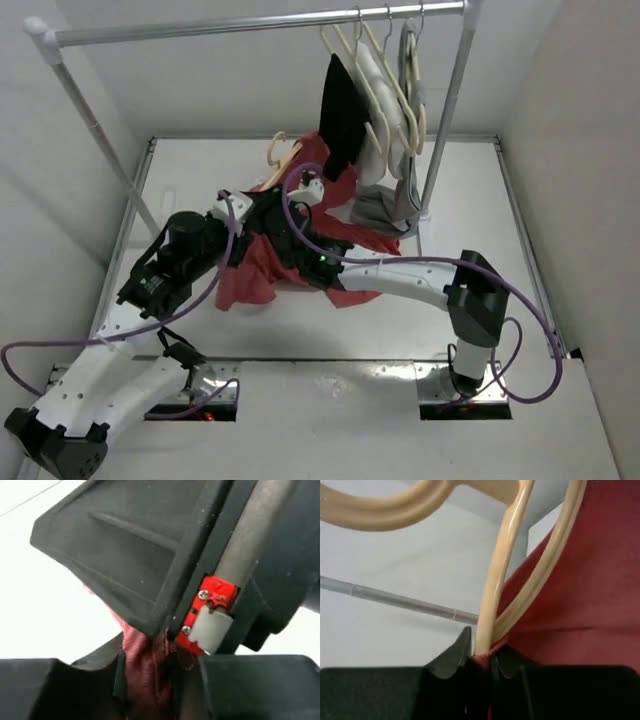}{Grasp the hanger neck with the left arm and lift the pink shirt onto the clothes rack.} &
\worldjudgeexample{8}{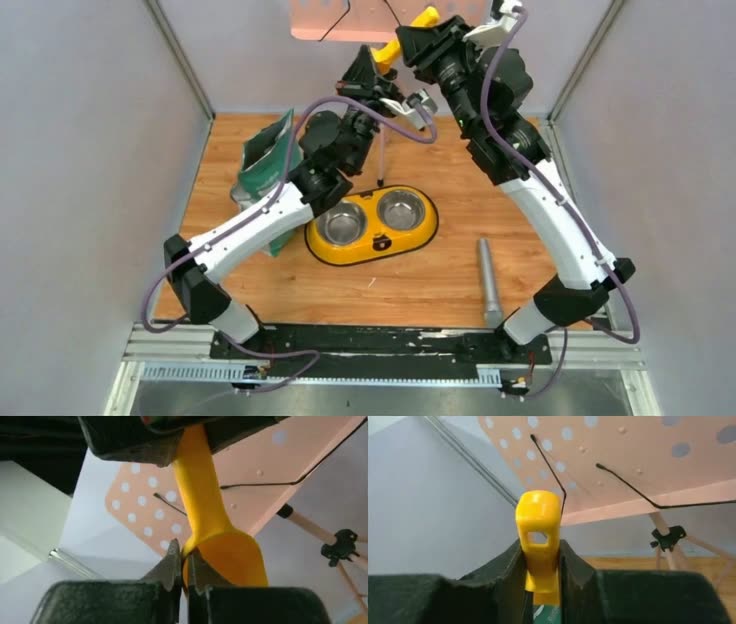}{Hand the yellow scoop from the left arm to the right arm.} &
\worldjudgeexample{9}{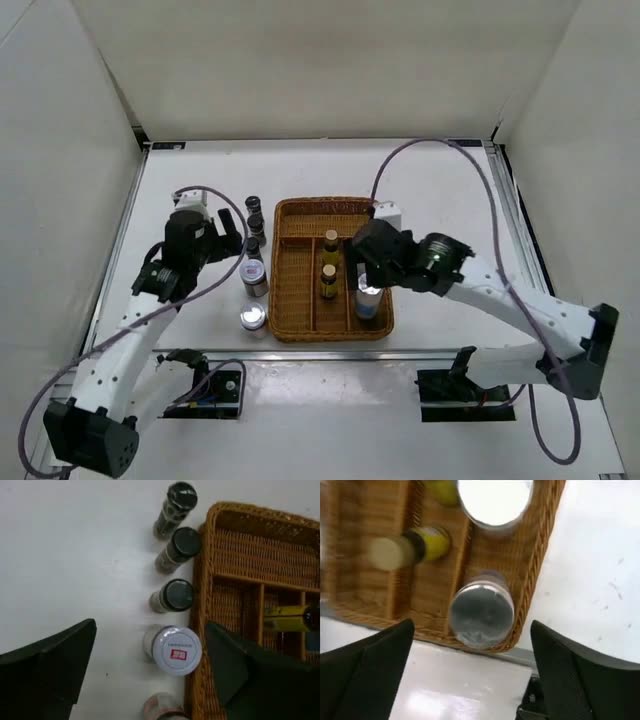}{Pick up the first wide glass jar by its lid with the left arm and place it in the upper-left basket compartment.} &
\worldjudgeexample{10}{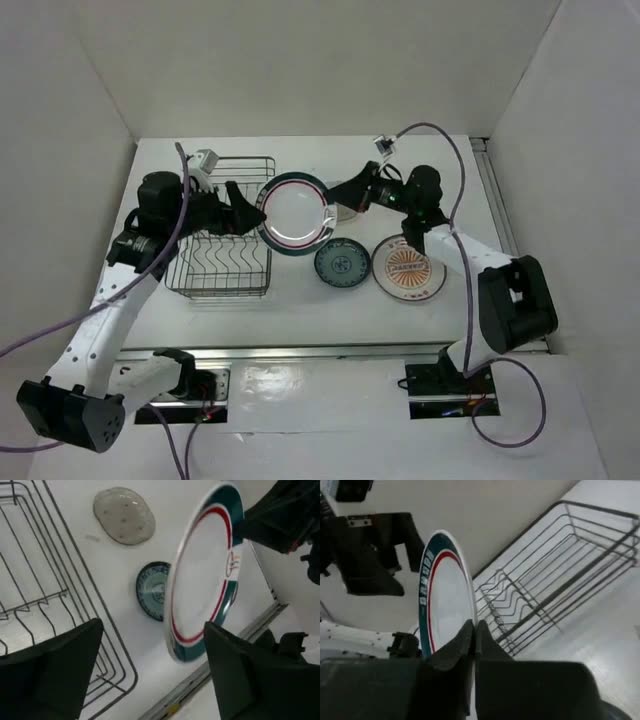}{Transfer the plate from the right arm to the left arm and insert it into the dish rack.}
\end{tabular}
\caption{\captionlead{Excerpt of the twenty WorldJudge manipulation tasks across diverse robot embodiments and camera layouts.}
Each cell shows the shared initial observation and instruction provided to every model.
Examples are grouped by robot embodiment, with dexterous-hand systems first and bimanual
YAM systems last.}
\label{fig:worldjudge-examples}
\end{figure}
\endgroup

\section{MolmoSpaces suite results}
\label{app:final-evaluation-tables}

Table~\ref{tab:molmospaces-suite-results} reports the nine suite scores underlying the
All-Combined result in Section~\ref{sec:molmospaces}. The suites cover articulated
manipulation, picking under changes in object distribution and visual conditions, and
placement specified by target identity, spatial relation, or color
\citep{molmospaces,deshpande_molmobot_2026}.

\begin{center}
\begin{minipage}{\textwidth}
\centering\reporttablesetup
\begin{tabularx}{\linewidth}{@{}lYrr@{}}
\toprule
Suite & What it tests & \shortstack[r]{Successes /\\trials} &
\shortstack[r]{Success\\(\%) $\uparrow$} \\
\midrule
Open-v1 & Open articulated household fixtures & 735/1{,}000 & 73.50 \\
Close-v1 & Close articulated household fixtures & 852/915 & 93.11 \\
\addlinespace
Pick-v1.5 & Grasp and lift THOR objects in procedural homes & 752/1{,}000 & 75.20 \\
Pick-v2-classic & Grasp and lift Objaverse objects; standard rendering & 513/1{,}000 & 51.30 \\
Pick-v2-filament & Same pick episodes; physically based rendering & 549/1{,}000 & 54.90 \\
Pick-v2-RandCam & Filament picking with a randomized external camera & 551/1{,}000 & 55.10 \\
\addlinespace
Pick-and-Place-v2 & Place an object in or on a named receptacle & 467/1{,}000 & 46.70 \\
Pick-and-Place-NextTo-v2 & Place beside a named target on the same support surface & 346/1{,}000 & 34.60 \\
Pick-and-Place-Color-v2 & Select a receptacle by color and place the object & 519/1{,}000 & 51.90 \\
\midrule
\textbf{All-Combined} & Equal-weighted mean across nine suites & --- & \textbf{\molmospacesScore} \\
\bottomrule
\end{tabularx}
\captionof{table}{\captionlead{Mochi 2 maintains similar picking success across renderer
and camera changes.} The three Pick-v2 variants share benchmark episodes and vary the
renderer or external camera, with success ranging from 51.30\% to 55.10\%.
Closing articulated fixtures is the highest-scoring suite (93.11\%); placing an object
beside a target on the same surface is the lowest (34.60\%). The other placement suites
test transport into or onto a receptacle and selection of that receptacle by color.
Entries report Oracle success, meaning task completion at any timestep. All-Combined
weights the nine suite rates equally.}
\label{tab:molmospaces-suite-results}
\end{minipage}
\end{center}

\section{Bimanual YAM executions}
\label{app:yam-executions}

The YAM rollout set spans 56 task and object conditions, numbered continuously
across Figures~\ref{fig:yam-executions-1}--\ref{fig:yam-executions-5}.
Each row shows seven chronological frames from one recording, covering intermediate
grasps, transfers, object interactions, and terminal frames.
Figure~\ref{fig:zero-shot-skills} summarizes rollouts 1--33 with three frames each.
We omit repeat trials and alternate views of the same behavior while retaining
distinct objects and commanded grasp strategies. Some clips are trimmed or sped up,
so frame spacing does not indicate wall-clock execution time. Rollout 41 is a
lunch-order packing excerpt rather than a complete order.

\noindent\begin{minipage}[t]{\linewidth}
\vspace{0pt}
\centering
\includegraphics[width=\linewidth]{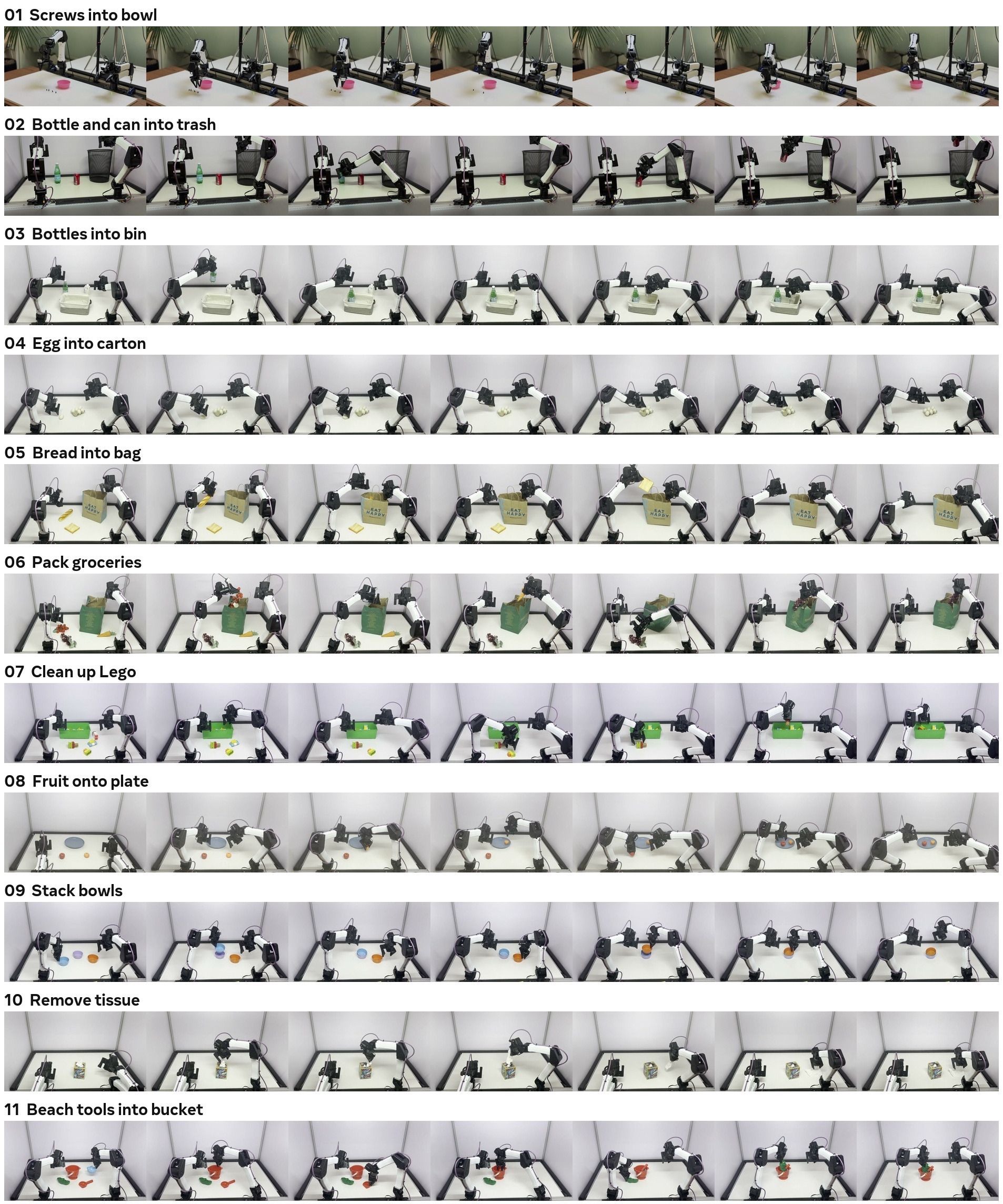}
\captionof{figure}{\captionlead{Seven frames capture each bimanual YAM execution
(executions 1--11).} Rows retain the task labels and numbering from
Figure~\ref{fig:zero-shot-skills}.}
\label{fig:yam-executions-1}
\end{minipage}\par

\clearpage
\noindent\begin{minipage}[t]{\linewidth}
\vspace{0pt}
\centering
\includegraphics[width=\linewidth]{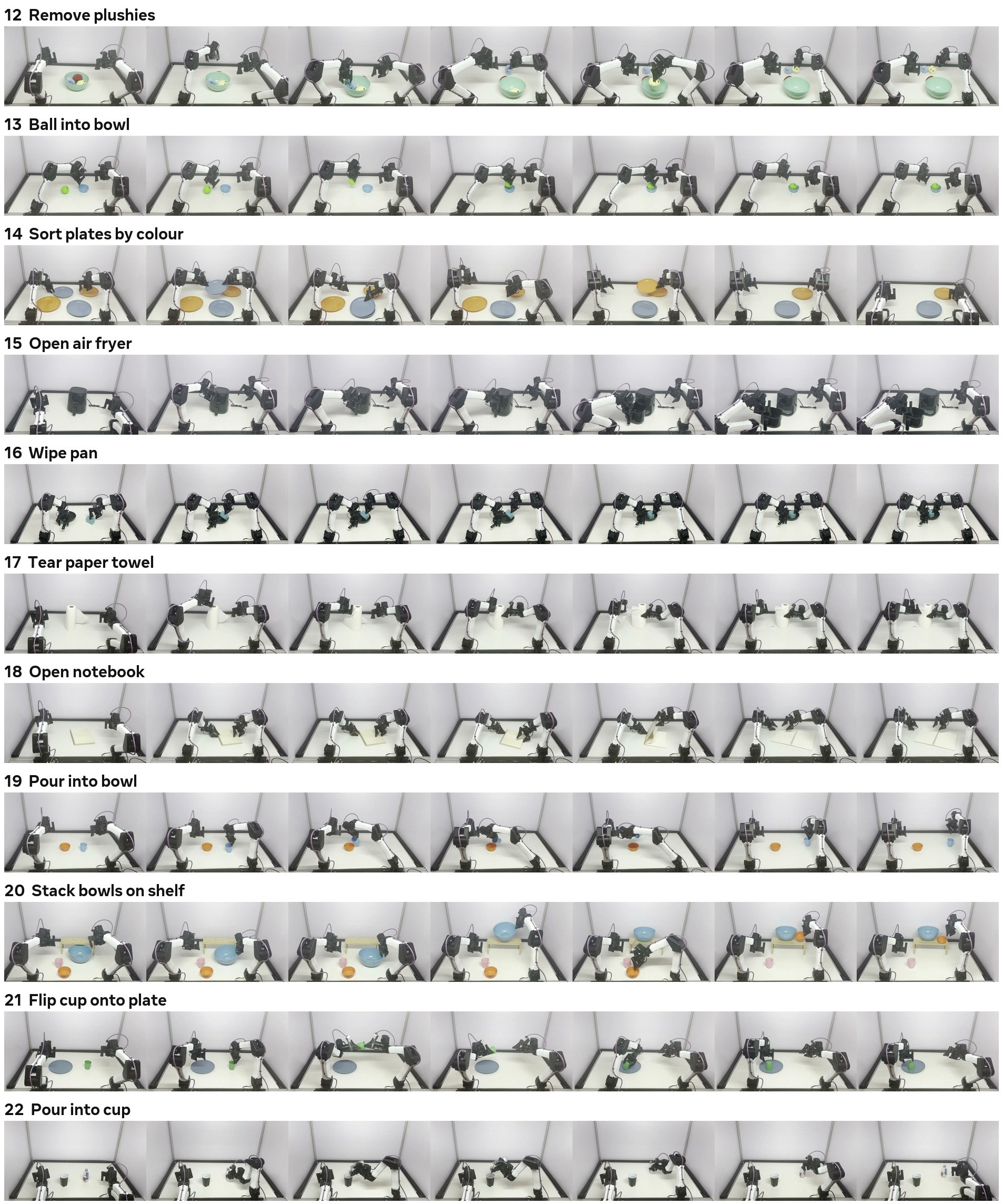}
\captionof{figure}{\captionlead{Seven frames capture each bimanual YAM execution
(executions 12--22).} Rows retain the task labels and numbering from
Figure~\ref{fig:zero-shot-skills}.}
\label{fig:yam-executions-2}
\end{minipage}\par

\clearpage
\noindent\begin{minipage}[t]{\linewidth}
\vspace{0pt}
\centering
\includegraphics[width=\linewidth]{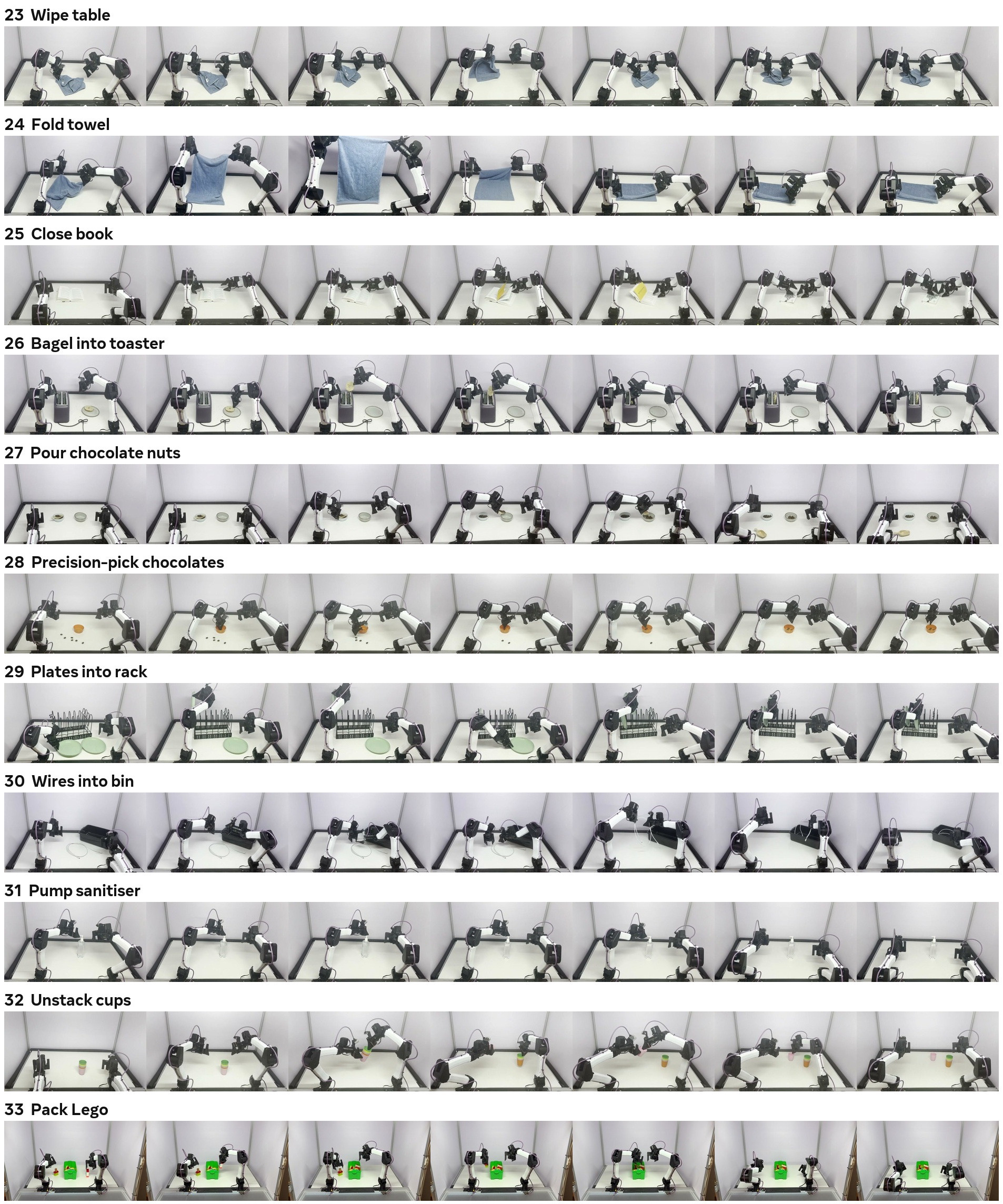}
\captionof{figure}{\captionlead{Seven frames capture each bimanual YAM execution
(executions 23--33).} Rows retain the task labels and numbering from
Figure~\ref{fig:zero-shot-skills}.}
\label{fig:yam-executions-3}
\end{minipage}\par

\clearpage
\noindent\begin{minipage}[t]{\linewidth}
\vspace{0pt}
\centering
\includegraphics[width=\linewidth]{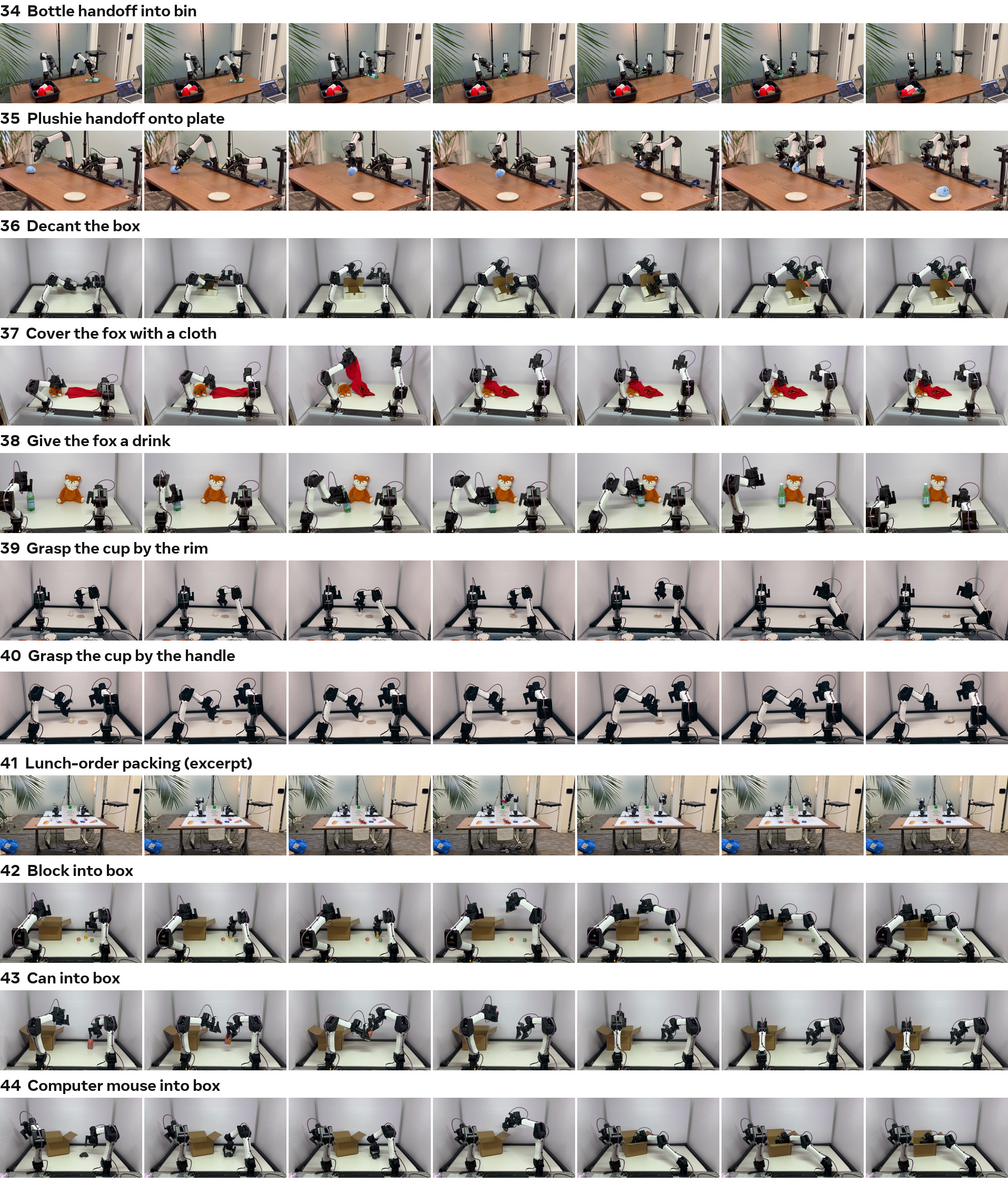}
\captionof{figure}{\captionlead{YAM rollouts span handoffs,
object interactions, and commanded grasp strategies (rollouts 34--44).} Rollouts 34, 35, and 41 use the
freestanding installation; the remaining rows use the enclosed installation.
Rollout 41 shows the available lunch-order packing excerpt.}
\label{fig:yam-executions-4}
\end{minipage}\par

\clearpage
\noindent\begin{minipage}[t]{\linewidth}
\vspace{0pt}
\centering
\includegraphics[width=0.97\linewidth]{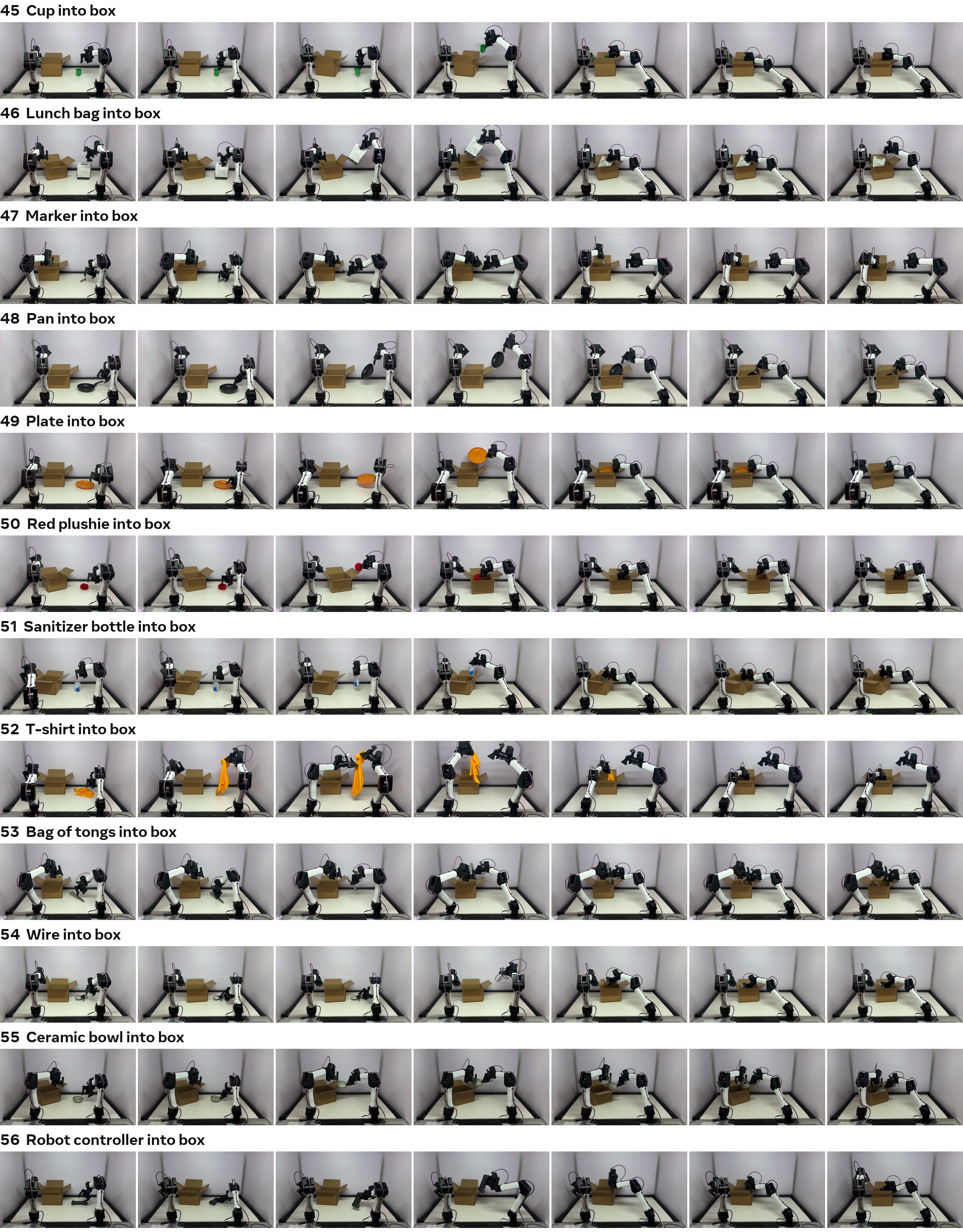}
\captionof{figure}{\captionlead{Box placement spans objects with different shapes
and grasp affordances (rollouts 45--56).} Rows span rigid and deformable objects,
including a cup, lunch bag, pan, T-shirt, wire, and robot controller. Rollouts 55 and 56
show one execution cycle from a repeated-playback composite.}
\label{fig:yam-executions-5}
\end{minipage}\par

\clearpage
\section{Dexterous humanoid executions}
\label{app:humanoid-filmstrips}

Figure~\ref{fig:zero-shot-humanoid} shows three frames from 20 Unitree G1 executions.
Figures~\ref{fig:humanoid-filmstrips-1} and~\ref{fig:humanoid-filmstrips-2} show seven
frames from all 21 executions, including the right-handed plush-placement variant omitted
from the main figure. We sample frames uniformly from 4\% through 97\% of each
clip to show intermediate grasps, transfers, and releases.

\noindent\begin{minipage}[t]{\linewidth}
\vspace{0pt}
\centering
\includegraphics[width=0.92\linewidth]{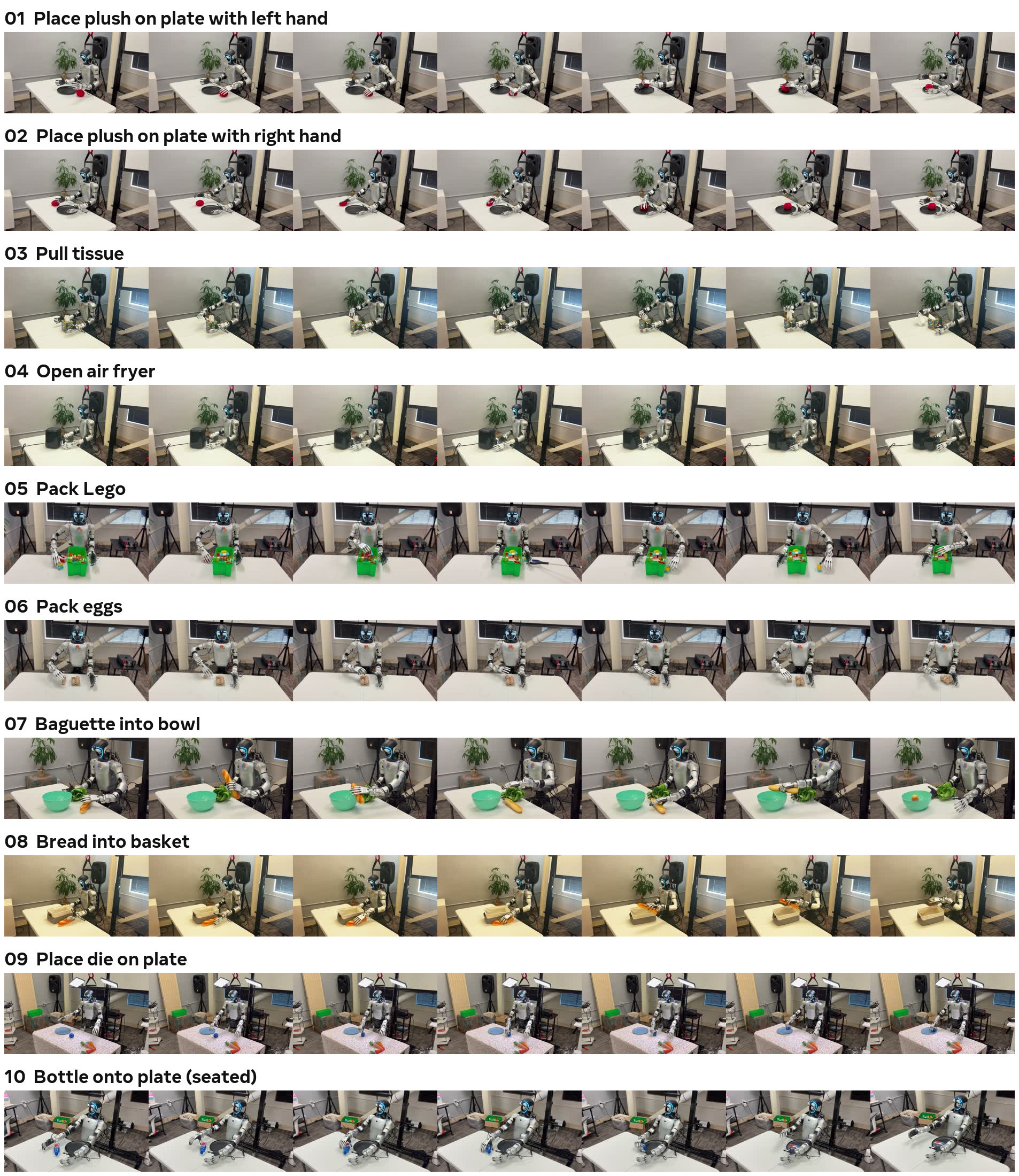}
\captionof{figure}{\captionlead{Seven frames capture each dexterous humanoid execution
(executions 1--10).} The examples cover left- and right-handed plush placement, tissue
pulling, air-fryer opening, Lego and egg packing, baguette and bread placement, and
placing a die and bottle on plates.}
\label{fig:humanoid-filmstrips-1}
\end{minipage}\par

\clearpage
\noindent\begin{minipage}[t]{\linewidth}
\vspace{0pt}
\centering
\includegraphics[width=\linewidth]{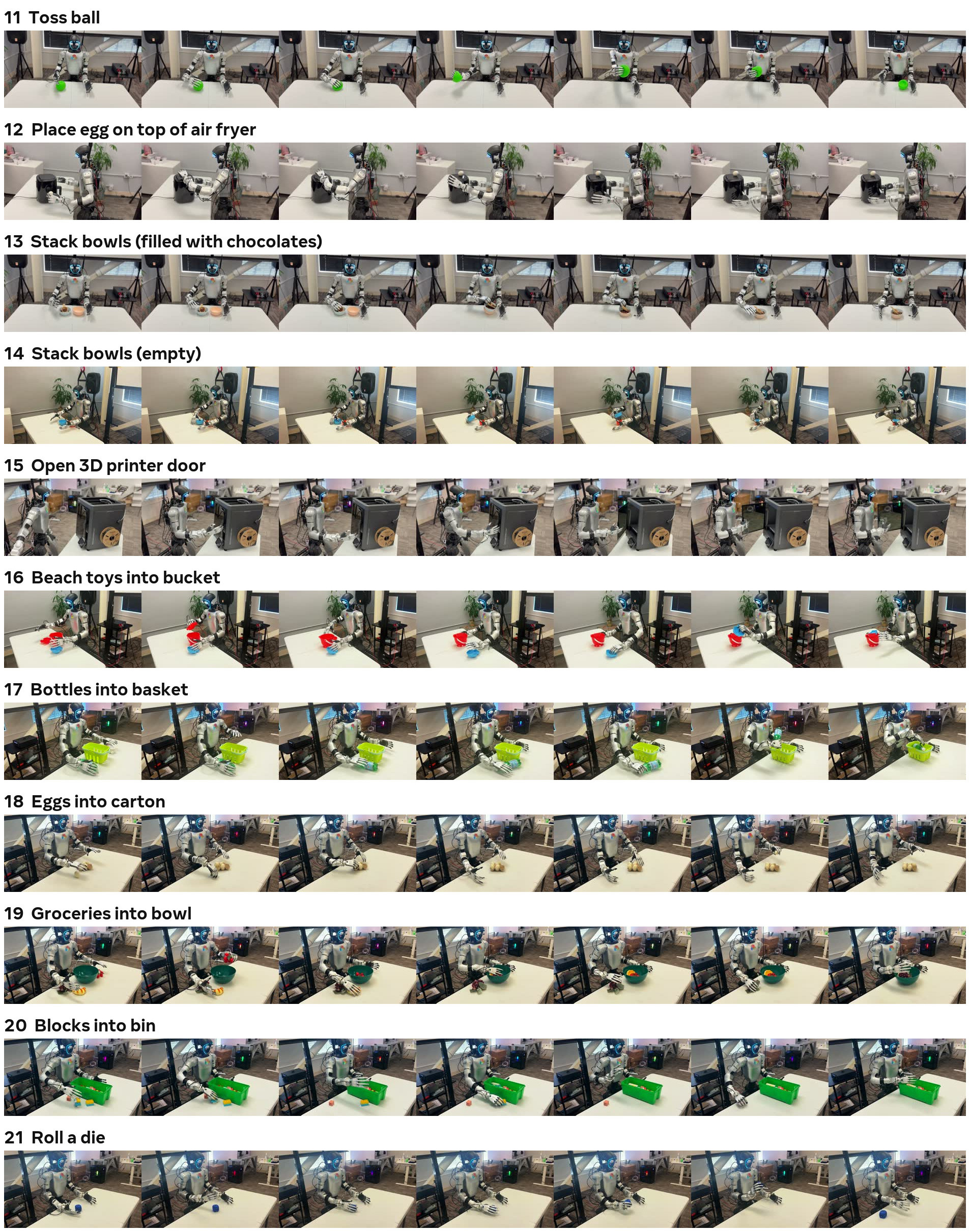}
\captionof{figure}{\captionlead{Seven frames capture each dexterous humanoid execution
(executions 11--21).} The examples cover ball tossing, egg placement, bowl stacking,
appliance and printer-door interaction, multi-object packing, and die rolling.}
\label{fig:humanoid-filmstrips-2}
\end{minipage}\par

\end{document}